\documentclass[letterpaper]{article}
\usepackage{aaai2027}
\usepackage[hyphens]{url}
\usepackage{graphicx}
\usepackage{natbib}
\usepackage{caption}
\usepackage{booktabs}
\usepackage{amsmath,amssymb}
\usepackage{array}
\usepackage{tikz}
\usetikzlibrary{arrows.meta,positioning}
\usepackage{enumitem}
\usepackage{placeins}
\usepackage{adjustbox}
\nocopyright
\newif\iffinal
\finaltrue
\setlist[enumerate]{topsep=2pt, itemsep=1pt, parsep=0pt}
\setlist[itemize]{topsep=2pt, itemsep=1pt, parsep=0pt}
\title{Auditing Confounds in Medical Classifiers with Calibrated Iterative Falsification Tests}
\author{Rez Samantha Z. Floresca\textsuperscript{1,*}, Edric Castel C. Hao\textsuperscript{2}}
\affiliations{\textsuperscript{1}Ateneo de Manila University\\
\textsuperscript{2}Analog Devices, Inc.}
\begin{document}
\maketitle
{\let\thefootnote\relax\footnotetext{\textsuperscript{*}Lead author. Contact: rez.samantha.floresca@\allowbreak student.ateneo.edu}}
\begin{abstract}
Clinical decision-support systems, including those that build patient-state representations from frozen encoders, depend on classifiers that are usually judged by an aggregate AUC, although a high AUC may come from acquisition source, patient identity, or recorded clinical variables that will not hold at a new hospital. However, existing shortcut tests examine one named cue and do not report their own error rates. We propose an iterative falsification audit for frozen-feature classifiers in which each verdict selects the next test. The audit combines a confound-stratified test that ablates shortcut and residual directions under random-direction and retrained-head controls, decision rules that assign a follow-up test to each outcome, and a planted-marker calibration that estimates the false-flag rate and power. On the planted marker, 0 of 20 splits per encoder were flagged when no association was present. The planted marker was detected in at least 80\% of splits for two of three encoders when its prevalence among tuberculosis (TB) cases was 0.7 to 0.9, with lower sensitivity for the TorchXRayVision (XRV) encoder. A full audit that adds a retrained-head criterion flagged the marker in all 50 repetitions for each of the three encoders from a prevalence of 0.8 and raised no flag in 200 repetitions per encoder at no association. We applied the audit to three disease settings built from public data. In TB radiographs, acquisition source was perfectly aligned with the disease label in training, and a classifier trained on Belarus TB cases and Radiological Society of North America (RSNA) normals achieved AUCs of 0.455 to 0.542 on source-matched Shenzhen and Montgomery data, while multilayer perceptron probes still decoded source after linear erasure (AUC 0.942 to 0.998). In glioma, ablating World Health Organization (WHO) grade collapsed predictions to a single class, which motivated grade-excluded refits that achieved discordant AUCs of 0.563 to 0.812 across imputation choices. In malaria, replacing estimated parasite pixels did not eliminate predictive performance (patient-grouped AUC 0.952 to 0.977), and uninfected cells retained information about patient infection status (AUC 0.948 to 0.953).
\end{abstract}
\section{Introduction}
\label{sec:intro}
Classifiers and frozen encoders that supply patient-state features to screening, decision-support, and simulation systems must keep working on records from a new hospital, scanner, or patient population. A high AUC on development data gives little assurance of this, because classifiers can reach it through features that correlate with the label but carry no diagnostic meaning \citep{zech2018variable, degrave2021shortcuts, geirhos2020shortcut}. A test for one named shortcut leaves the others unexamined, and a confirmed shortcut raises the further question of whether disease signal remains. We use \emph{confound} for a label-aligned variable and \emph{shortcut} for one the classifier relies on instead of disease signal.

However, most prior work tests one named shortcut or locates a cue once it is suspected (Section~\ref{sec:related}). To our knowledge, no published shortcut audit for medical imaging states what each outcome should lead to next, reports its own false-flag rate and power, or checks for nonlinear leakage after linear erasure. To give clinical teams a check on what a classifier has learned before they rely on it, we propose an \emph{iterative falsification audit} in which each verdict selects the next test (Section~\ref{sec:method}) and apply it to three disease settings built from public data where a candidate shortcut can be named and its influence on the classifier is unknown. The audit operates on frozen encoder features, held-out data, and one candidate variable, which lets a team run it on a classifier built from a third-party encoder. The settings include tuberculosis (TB) and malaria screening, where sites differ in equipment and population, and a shortcut in an encoder that feeds a trajectory simulator may carry into every simulated trajectory.

This study makes four contributions. The priority statements are relative to the closest prior work, which Appendix~\ref{app:search} compares gap by gap (G1 to G8).
\begin{enumerate}
\item We introduce an iterative falsification audit for frozen-feature medical classifiers. To our knowledge, it is the first medical-imaging shortcut audit that reports its own false-flag rate and power, estimated on a planted marker of controlled strength across three frozen TB encoders (Section~\ref{sec:res-cal}, G1).
\item To our knowledge, no earlier radiograph study applies Least-squares Concept Erasure (LEACE) and iterative nullspace projection (INLP) to a label-coincident source confound and probes the result with nonlinear models. We show that linear erasure leaves source decodable and that transported erasers remove less of the linear source signal than erasers fitted in the target encoder (Section~\ref{sec:res-tb}, G2, and Appendix~\ref{app:transport}, G3).
\item To our knowledge, we give the first evaluation of a TB detector trained on Belarus cases and Radiological Society of North America (RSNA) normals on source-matched data, where AUC was 0.455 to 0.542 (Section~\ref{sec:res-tb}, G4).
\item To our knowledge, no earlier study audits World Health Organization (WHO) grade as a shortcut for isocitrate dehydrogenase (IDH) prediction on The Cancer Genome Atlas (TCGA) or tests whether uninfected cells in the National Institutes of Health (NIH) malaria images carry patient infection status. We find that ablating grade collapses predictions to a constant and that uninfected cells predict patient infection status at AUC 0.948 to 0.953 (Sections~\ref{sec:res-glioma} and~\ref{sec:res-malaria}, G6 and G5).
\end{enumerate}

\section{Related Work}
\label{sec:related}
Reported shortcuts in medical imaging include site identity \citep{zech2018variable}, patient attributes \citep{jabbour2020shortcuts}, chest drains \citep{jimenez2022detecting}, and regions outside the lungs \citep{maguolo2020critic}, and TB classifiers lose accuracy on other populations \citep{sathitratanacheewin2018tb}. Error auditing can also find hidden low-performing subsets without a prior hypothesis \citep{oakdenrayner2020hidden}, attribute encoding has been linked to unfairness \citep{brown2023shortt}, layer-wise probes locate drain and scanner cues \citep{pedersen2026probes}, and synthetic edits test reliance on off-target findings \citep{cooke2025roentmod}. In brain MRI, iterative nullspace projection reduces site-related signals in embeddings \citep{rahbar2026site}.

Erasing a linearly encoded cue may leave the information itself intact. INLP \citep{ravfogel2020nullit} and LEACE \citep{belrose2023leace} target concepts detectable by linear probes, but ablating a probe direction leaves open whether the corresponding information is necessary for prediction, because a refitted probe may recover it \citep{jiang2026refit}. Most of these studies test a named or suspected cue, and we found none that calibrates an audit on a planted shortcut, checks erasure with nonlinear probes or across encoders, or tests patient state in uninfected malaria cells.

\section{Method and Data}
\label{sec:method}
The audit names a candidate shortcut $s$, stratifies held-out samples by concordance with it, ablates shortcut and residual directions under retrained-head and random-direction controls, and uses the verdict to select a targeted follow-up. A planted marker calibrates the audit itself (Figure~\ref{fig:pipeline} in Appendix~\ref{app:figure}).

In the stratified test, let $z$ be a frozen feature vector (an encoder output, or the input variables for tabular glioma data), $y$ the label, and $s$ a binary candidate shortcut. Held-out samples are \emph{concordant} when $s$ agrees with $y$ as it does in training and \emph{discordant} otherwise, and a classifier that relies on $s$ scores lower on discordant samples. A lower discordant score is consistent with reliance but can also reflect subgroup difficulty. We fit a logistic classifier with weight vector $d_c$ and a logistic probe for $s$ with weight vector $d_s$. The \emph{residual direction} $d_r$ is the part of $d_c$ orthogonal to $d_s$. \emph{Ablating} a direction $d$, normalized to $\hat d=d/\lVert d\rVert$, replaces $z$ by $z-(z^\top\hat d)\hat d$.

Because $d_r$ is built from the classifier, ablating it is expected to damage that classifier. In the three disease settings, each ablation is therefore reported with the original head, with a head retrained on ablated features, and against covariance-matched random directions (200 for the original head and 30 for retrained heads), which gives an empirical $p$-value. For a confound with known labels (TB source) we apply LEACE and up to 200 rounds of INLP, then probe held-out data with linear, multilayer perceptron (MLP), and histogram gradient-boosting (HGB) probes. Random-direction $p$-values are reported uncorrected as descriptive evidence, because 200 directions bound the smallest attainable $p$-value at 0.005 and Holm correction within family leaves none of the 72 TB and malaria ablation-control tests and two of the six glioma tests significant. The verdicts that bear on clinical use rest on held-out AUCs with bootstrap intervals and on the calibrated flag criteria.

After the ablations, the decision rules select the next test (Table~\ref{tab:summary}). If the tested shortcut is not supported, we search for other variables aligned with the label (source, patient). If it is supported, we test whether disease signal survives without it (a \emph{refit} with the shortcut variable excluded from the inputs). If a restricted view stays predictive, we add views and groupings that separate competing explanations. A negative verdict rules out only the tested form of reliance under the conditions the calibration covers.

To estimate the audit's own error rates, we plant a bright corner block with a soft gradient in Shenzhen and Montgomery radiographs with $P(\text{marker}\mid \text{TB})=\rho$, where $\rho$ is the marker prevalence among TB cases and $1-\rho$ the prevalence among normals, which makes $\rho=0.5$ the no-association setting and $\rho=1$ perfect association. Over 20 splits per $\rho$ the one-step audit flags reliance when LEACE on the recovered marker direction raises AUC on marker-flipped test images by more than 0.02 and above the 95th percentile of random directions. The full audit also requires the marker to be decodable and the lower bound of the concordant-minus-flipped AUC to exceed 0.02, and it accepts a retrained-head criterion as evidence, in which a head retrained after erasing the marker direction loses more than 0.02 AUC and more than the 95th percentile of heads retrained after erasing random directions. When neither criterion is met and an MLP probe still decodes the marker after linear erasure, the full audit escalates to INLP. The full audit is evaluated over 50 repetitions per $\rho$, and its false-flag rate is estimated over 200 repetitions at $\rho=0.5$. Bracketed ranges are 95\% bootstrap intervals.

For TB, cases from Belarus TB Portals \citep{rosenthal2017tbportals}, 516 pulmonary-only (group A) and 532 with extrapulmonary disease (group B), are paired with 8{,}851 normals from the RSNA Pneumonia Challenge \citep{shih2019rsna}, a combined population that we call Belarus/RSNA. The first candidate shortcut is extrapulmonary involvement (group A vs.\ B), and the second is acquisition source. Shenzhen and Montgomery radiographs \citep{jaeger2014montgomeryshenzhen}, where TB and normals share an acquisition pipeline, provide a source-matched evaluation. Features come from the DenseNet-121 \citep{huang2017densenet} of TorchXRayVision \citep{cohen2022torchxrayvision} (XRV, 1024-d, trained on a pool that includes RSNA images), ResNet-50 \citep{he2016resnet}, and DINOv2-small \citep{oquab2024dinov2} (DINOv2), and XRV is also run on harmonized images. The extended calibration also uses RAD-DINO and BiomedCLIP (Appendix~\ref{app:additional}).

The glioma setting uses tabular TCGA data \citep{ceccarelli2016glioma} from cBioPortal \citep{cerami2012cbioportal,gao2013cbioportal} for 995 patients with IDH status. The candidate shortcut is WHO grade as recorded in TCGA, and the molecular markers O6-methylguanine-DNA methyltransferase (MGMT), 1p/19q, and telomerase reverse transcriptase (TERT) are the other inputs. TCGA labels predate the 2021 WHO classification \citep{louis2021who}. The test set has 257 concordant and 141 discordant (IDH-wildtype lower-grade or IDH-mutant glioblastoma) patients, and training uses concordant patients only.

For malaria, the images are NIH thin-smear cells \citep{rajaraman2018malaria}, encoded by ResNet-50, an ImageNet-trained DenseNet-121, and DINOv2 on six views: the full image, the parasite region, the red blood cell (RBC) view, a random off-center crop, grayscale, and the cell silhouette. The RBC view replaces estimated parasite pixels with the median cell color. The candidate shortcut is staining, defined as a high-versus-low split of mean cell saturation. Evaluation is 5-fold cross-validation grouped by 200 patient identifiers parsed from file names (patient-grouped splits).

\begin{figure*}[t]
\centering
\includegraphics[width=\textwidth]{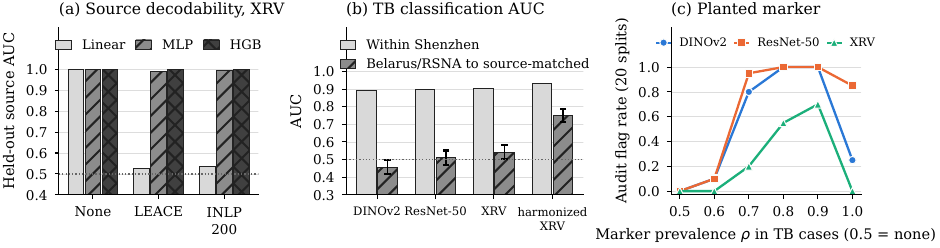}
\caption{(a)~Held-out source-probe AUC after erasing source in XRV features (chance 0.5). (b)~TB classification AUC within Shenzhen (cross-validated) and for the Belarus/RSNA-trained classifier on source-matched data, including XRV on harmonized images (95\% bootstrap intervals). (c)~Fraction of 20 splits in which the one-step audit flags reliance on a planted marker, by prevalence $\rho$ in TB cases.}
\label{fig:main}
\end{figure*}

\section{Results}
\label{sec:results}
\begin{table}[!htbp]
\centering\footnotesize
\begin{tabular}{@{}p{0.15\columnwidth}p{0.80\columnwidth}@{}}
\toprule
Setting & Audit trace: first verdict, selected follow-up, conclusion \\
\midrule
TB & Extrapulmonary shortcut not supported within cases $\rightarrow$ search for label-aligned variables, source found coincident with the label $\rightarrow$ LEACE and INLP, MLP probes still decode source (AUC 0.942 to 0.998) $\rightarrow$ source confound, external AUC 0.455 to 0.542 \\
Glioma & Grade ablation gives a constant $\rightarrow$ grade-excluded refit $\rightarrow$ IDH signal remains in four of five refits (discordant AUC 0.624 to 0.812, and 0.563 with missingness flags) \\
Malaria & Staining ablation null, RBC view predictive $\rightarrow$ crop, grayscale, and patient-grouped controls, patient-state test $\rightarrow$ uninfected cells predict patient status, AUC 0.948 to 0.953 \\
\bottomrule
\end{tabular}
\caption{Audit trace in each setting, from the first verdict through the follow-up test it selected to the conclusion.}
\label{tab:summary}
\end{table}
\subsection{Calibration on a Planted Marker}
\label{sec:res-cal}
We begin with the calibration, which gives the false-flag rate and power used to interpret the later settings. At $\rho=0.5$ the one-step audit, which applies the LEACE criterion alone, flagged no split (0 of 20 per encoder, giving a one-sided 95\% upper bound of 0.14 on the false-flag rate). For DINOv2 and ResNet-50 the flag rate was 0.80 and 0.95 at $\rho=0.7$ and 1.00 at $\rho=0.8$ and $0.9$ (Figure~\ref{fig:main}c). The main TB encoder, XRV, had lower power, with flag rates of 0.20, 0.55, and 0.70 at $\rho=0.7$, $0.8$, and $0.9$, and 0.00 at $\rho=1.0$, where the flag rate of DINOv2 also fell (0.25, against 0.85 for ResNet-50). The recovered XRV direction aligned weakly with the planted one (cosine 0.30 to 0.34). A negative LEACE criterion on XRV features therefore leaves reliance open, and XRV power is not monotone in $\rho$.

The full audit flagged the marker in 40 to 50 of 50 repetitions at $\rho=0.7$ and in all 50 from $\rho=0.8$ for DINOv2, ResNet-50, and XRV, including $\rho=1.0$, where the marker coincides with the label and its erasure also removes the linearly encoded disease signal, which makes the retrained head collapse. At $\rho=0.5$ it raised no flag in 200 repetitions for any of 21 encoder and marker combinations. It also raised no flag in 100 natural negative-control splits for each of five encoders, where source is decodable and carries no label information. Because the 200 repetitions resample the same 800 radiographs or 8{,}000 cell images, the one-sided 95\% upper bound of 0.015 on the false-flag rate holds for these image sets. The follow-up tests in the natural settings are evaluated through held-out AUCs with bootstrap intervals, and Holm and Benjamini-Hochberg corrections are applied across the 178 hypothesis tests of the study. Appendix~\ref{app:additional} reports further markers, domains, published tests, and fine-tuned encoders.

\subsection{TB: Extrapulmonary Involvement and Acquisition Source}
\label{sec:res-tb}
Turning to the TB classifier, the first candidate shortcut is extrapulmonary involvement. The extrapulmonary direction was fit within TB-positive cases that all come from Belarus TB Portals, and the test therefore addresses reliance on involvement within those cases. In all three encoders, ablating it changed positive-class accuracy by at most 0.003, and extrapulmonary involvement was therefore not supported as a shortcut within cases. In XRV it lowered normal-class accuracy from 0.998 to 0.894 (uncorrected $p=0.01$ against random directions, pooled over 10 seeds), and a retrained head restored 0.998 (Appendix~\ref{app:tb}). Residual-direction ablation lowered positive-class accuracy to 0.231 and 0.330 in XRV, and a retrained head recovered it. Head recovery leaves open whether the direction is dispensable, and because both groups share the Belarus source, the test cannot detect reliance on format.

Following the decision rule for an unsupported shortcut, the search for label-aligned variables identified acquisition source, which was decodable at AUC 1.000 (DINOv2, ResNet-50) and 0.999 (XRV). Every Belarus image is TB-positive and every RSNA image normal, which confounds source and disease label perfectly in training. The Belarus/RSNA-trained classifier scored AUC 0.455 [0.417, 0.499], 0.511 [0.471, 0.552], and 0.542 [0.503, 0.584] for DINOv2, ResNet-50, and XRV on combined Shenzhen and Montgomery data (Figure~\ref{fig:main}b). The evaluation data come from different acquisition pipelines and approximate transfer to a new site, although they also differ in population from Belarus and RSNA, which prevents attributing the performance drop to format alone. Harmonizing format raised the XRV classifier's AUC from 0.542 to 0.752 [0.715, 0.785] on source-matched data, which is consistent with a format contribution. Source remained decodable after harmonization (AUC 0.999), which is consistent with a further contribution from population differences, and image metadata alone reached AUC 0.748 within the source-matched data, which indicates that label-aligned image properties remain.

We next tested whether erasing the source direction removes source information. LEACE reduced linear source-probe AUCs to 0.446 to 0.526 across feature sets, near chance, in one step. MLP probes still achieved AUCs of 0.989 to 0.998, while HGB probes achieved 0.983 to 1.000. INLP required 100 to 200 rounds to bring linear probes to chance, yet MLP AUCs after 200 rounds remained at 0.942 to 0.995 across feature sets (Figure~\ref{fig:main}a shows XRV). A linear-only audit would therefore report source as erased while nonlinear probes still decode it. Source-matched TB classification was largely preserved after LEACE (XRV AUC 0.808 before and 0.825 after). Followed in order, the verdicts passed from an unsupported shortcut to a source confound consistent with the external failure, which gives a clinical team a sequence of findings to act on in place of a single AUC.

\subsection{Glioma: Predictions Become Constant After Grade Ablation}
\label{sec:res-glioma}
With grade as input, the glioma classifier reached concordant AUC 1.000 and discordant AUC 0.000, as implied by the subgroup definition, and the grade direction had cosine 1.00 with the classifier direction, leaving no residual direction. Because training uses concordant patients, for whom grade determines IDH status, the two directions coincide by construction, and ablating the direction made the classifier predict IDH-mutant for every patient (accuracy 0.490 on concordant patients).

Because the ablation collapses to a constant, the conclusion rests on the grade-excluded refit. With zero imputation it reached concordant AUC 0.877 (SD 0.014 over 20 splits) and discordant AUC 0.738 [0.649, 0.823]. Discordant AUC was 0.812 with median imputation, 0.563 with median imputation and missingness flags, 0.624 without 1p/19q, and 0.638 without 1p/19q and TERT. Taken together, the refits retain an IDH signal without grade in four of five variants (partly definitional through 1p/19q, Appendix~\ref{app:glioma}), and its size depends on how missing values are handled (the interval includes 0.5 for the missingness-flag variant).

\subsection{Malaria: Signal After Parasite-Pixel Replacement}
\label{sec:res-malaria}
Patient-grouped AUC was close to cell-level AUC (0.976 vs.\ 0.982 for ResNet-50), which indicates that patient overlap does not account for the high values. Stain color is one candidate explanation, and a saturation-defined staining ablation left ResNet-50 accuracy at 0.926, equal to the baseline ($p>0.9$), while grayscale and color-only features stayed near the full image (0.969 to 0.989). When estimated parasite pixels were replaced, the RBC view still reached AUC 0.952 to 0.977, against 0.808 to 0.849 for the random crop. The source of this signal remains ambiguous, because the flat patch can itself mark infected cells, residual parasite pixels may survive the mask, and the crop differs in size and position.

Because cell-level cues can also reflect the patient, we tested uninfected cells alone, which predicted patient infection status at patient-level AUC (scores averaged per patient) 0.948 to 0.953, and a probe identified the correct patient among 200 at top-1 accuracy 0.50 to 0.59 (chance 0.005). These results are consistent with a slide-level or patient-level cue, which cell-level splits can leak \citep{hou2026malarianet}, and slide metadata would be needed to separate the two.

\section{Limitations and Conclusion}
\label{sec:limits}
The calibration covers synthetic markers and natural controls built from acquisition source, although real cues need not resemble synthetic ones. The glioma signal that is independent of grade was weaker in an external cohort in four of five variants (Appendix~\ref{app:additional}), and slide metadata would be needed to identify the source of the malaria patient-state result. All data are public and retrospective, and the evidence therefore concerns transfer between public sources. A clinical team should run the audit on its own hospital data, report a negative verdict together with the calibrated detection rate, and add prospective validation.

\bibliography{ref}

@article{geirhos2020shortcut,
  title   = {Shortcut learning in deep neural networks},
  author  = {Geirhos, Robert and Jacobsen, J{\"o}rn-Henrik and Michaelis, Claudio and Zemel, Richard and Brendel, Wieland and Bethge, Matthias and Wichmann, Felix A.},
  journal = {Nature Machine Intelligence},
  volume  = {2},
  number  = {11},
  pages   = {665--673},
  year    = {2020},
  doi     = {10.1038/s42256-020-00257-z}
}

@article{degrave2021shortcuts,
  title   = {{AI} for radiographic {COVID}-19 detection selects shortcuts over signal},
  author  = {DeGrave, Alex J. and Janizek, Joseph D. and Lee, Su-In},
  journal = {Nature Machine Intelligence},
  volume  = {3},
  number  = {7},
  pages   = {610--619},
  year    = {2021},
  doi     = {10.1038/s42256-021-00338-7}
}

@inproceedings{cohen2022torchxrayvision,
  title     = {{TorchXRayVision}: A library of chest {X}-ray datasets and models},
  author    = {Cohen, Joseph Paul and Viviano, Joseph D. and Bertin, Paul and Morrison, Paul and Torabian, Parsa and Guarrera, Matteo and Lungren, Matthew P. and Chaudhari, Akshay and Brooks, Rupert and Hashir, Mohammad and Bertrand, Hadrien},
  booktitle = {Proceedings of the 5th International Conference on Medical Imaging with Deep Learning},
  series    = {Proceedings of Machine Learning Research},
  volume    = {172},
  pages     = {231--249},
  year      = {2022},
  publisher = {PMLR}
}

@article{ceccarelli2016glioma,
  title   = {Molecular profiling reveals biologically discrete subsets and pathways of progression in diffuse glioma},
  author  = {Ceccarelli, Michele and Barthel, Floris P. and Malta, Tathiane M. and Sabedot, Thais S. and Salama, Sofie R. and Murray, Bradley A. and Morozova, Olena and Newton, Yulia and Radenbaugh, Amie and Pagnotta, Stefano M. and others},
  journal = {Cell},
  volume  = {164},
  number  = {3},
  pages   = {550--563},
  year    = {2016},
  doi     = {10.1016/j.cell.2015.12.028}
}

@article{louis2021who,
  title   = {The 2021 {WHO} classification of tumors of the central nervous system: a summary},
  author  = {Louis, David N. and Perry, Arie and Wesseling, Pieter and Brat, Daniel J. and Cree, Ian A. and Figarella-Branger, Dominique and Hawkins, Cynthia and Ng, H. K. and Pfister, Stefan M. and Reifenberger, Guido and Soffietti, Riccardo and von Deimling, Andreas and Ellison, David W.},
  journal = {Neuro-Oncology},
  volume  = {23},
  number  = {8},
  pages   = {1231--1251},
  year    = {2021},
  doi     = {10.1093/neuonc/noab106}
}

@article{rajaraman2018malaria,
  title   = {Pre-trained convolutional neural networks as feature extractors toward improved malaria parasite detection in thin blood smear images},
  author  = {Rajaraman, Sivaramakrishnan and Antani, Sameer K. and Poostchi, Mahdieh and Silamut, Kamolrat and Hossain, Md A. and Maude, Richard J. and Jaeger, Stefan and Thoma, George R.},
  journal = {PeerJ},
  volume  = {6},
  pages   = {e4568},
  year    = {2018},
  doi     = {10.7717/peerj.4568}
}

@article{jaeger2014montgomeryshenzhen,
  title   = {Two public chest {X}-ray datasets for computer-aided screening of pulmonary diseases},
  author  = {Jaeger, Stefan and Candemir, Sema and Antani, Sameer and W{\'a}ng, Y{\`\i}-Xi{\'a}ng J. and Lu, Pu-Xuan and Thoma, George},
  journal = {Quantitative Imaging in Medicine and Surgery},
  volume  = {4},
  number  = {6},
  pages   = {475--477},
  year    = {2014},
  doi     = {10.3978/j.issn.2223-4292.2014.11.20}
}

@inproceedings{ravfogel2020nullit,
  title     = {Null It Out: Guarding Protected Attributes by Iterative Nullspace Projection},
  author    = {Ravfogel, Shauli and Elazar, Yanai and Gonen, Hila and Twiton, Michael and Goldberg, Yoav},
  booktitle = {Proceedings of the 58th Annual Meeting of the Association for Computational Linguistics},
  pages     = {7237--7256},
  year      = {2020},
  publisher = {Association for Computational Linguistics},
  doi       = {10.18653/v1/2020.acl-main.647}
}

@article{zhao2021cgga,
  title   = {Chinese Glioma Genome Atlas ({CGGA}): A comprehensive resource with functional genomic data from Chinese glioma patients},
  author  = {Zhao, Zheng and Zhang, Ke-Nan and Wang, Qiangwei and Li, Guanzhang and Zeng, Fan and Zhang, Ying and Wu, Fan and Chai, Ruichao and Wang, Zheng and Zhang, Chuanbao and Zhang, Wei and Bao, Zhaoshi and Jiang, Tao},
  journal = {Genomics, Proteomics \& Bioinformatics},
  volume  = {19},
  number  = {1},
  pages   = {1--12},
  year    = {2021},
  doi     = {10.1016/j.gpb.2020.10.005}
}

@article{shih2019rsna,
  title   = {Augmenting the National Institutes of Health chest radiograph dataset with expert annotations of possible pneumonia},
  author  = {Shih, George and Wu, Carol C. and Halabi, Safwan S. and Kohli, Marc D. and Prevedello, Luciano M. and Cook, Tessa S. and Sharma, Arjun and Amorosa, Judith K. and Arteaga, Veronica and Galperin-Aizenberg, Maya and Gill, Ritu R. and Godoy, Myrna C. B. and Hobbs, Stephen and Jeudy, Jean and Laroia, Archana and Shah, Palmi N. and Vummidi, Dharshan and Yaddanapudi, Kavitha and Stein, Anouk},
  journal = {Radiology: Artificial Intelligence},
  volume  = {1},
  number  = {1},
  pages   = {e180041},
  year    = {2019},
  doi     = {10.1148/ryai.2019180041}
}

@article{rosenthal2017tbportals,
  title   = {The {TB} Portals: An open-access, web-based platform for global drug-resistant tuberculosis data sharing and analysis},
  author  = {Rosenthal, Alex and Gabrielian, Andrei and Engle, Eric and Hurt, Darrell E. and Alexandru, Sofia and Crudu, Valeriu and Sergueev, Eugene and Kirichenko, Valery and Lapitskii, Vladzimir and Snezhko, Eduard and others},
  journal = {Journal of Clinical Microbiology},
  volume  = {55},
  number  = {11},
  pages   = {3267--3282},
  year    = {2017},
  doi     = {10.1128/JCM.01013-17}
}

@article{zech2018variable,
  title   = {Variable generalization performance of a deep learning model to detect pneumonia in chest radiographs: A cross-sectional study},
  author  = {Zech, John R. and Badgeley, Marcus A. and Liu, Manway and Costa, Anthony B. and Titano, Joseph J. and Oermann, Eric K.},
  journal = {PLOS Medicine},
  volume  = {15},
  number  = {11},
  pages   = {e1002683},
  year    = {2018},
  doi     = {10.1371/journal.pmed.1002683}
}

@inproceedings{jabbour2020shortcuts,
  title     = {Deep Learning Applied to Chest {X}-Rays: Exploiting and Preventing Shortcuts},
  author    = {Jabbour, Sarah and Fouhey, David and Kazerooni, Ella and Sjoding, Michael W. and Wiens, Jenna},
  booktitle = {Proceedings of the 5th Machine Learning for Healthcare Conference},
  series    = {Proceedings of Machine Learning Research},
  volume    = {126},
  pages     = {750--782},
  year      = {2020},
  publisher = {PMLR}
}

@inproceedings{jimenez2022detecting,
  title     = {Detecting Shortcuts in Medical Images -- A Case Study in Chest {X}-rays},
  author    = {Jim{\'e}nez-S{\'a}nchez, Amelia and Juodelyte, Dovile and Chamberlain, Bethany and Cheplygina, Veronika},
  booktitle = {2023 IEEE 20th International Symposium on Biomedical Imaging (ISBI)},
  year      = {2023}
}

@article{maguolo2020critic,
  title   = {A Critic Evaluation of Methods for {COVID-19} Automatic Detection from {X-Ray} Images},
  author  = {Maguolo, Gianluca and Nanni, Loris},
  journal = {Information Fusion},
  volume  = {76},
  pages   = {1--7},
  year    = {2021},
  doi     = {10.1016/j.inffus.2021.04.008}
}

@inproceedings{oakdenrayner2020hidden,
  title     = {Hidden Stratification Causes Clinically Meaningful Failures in Machine Learning for Medical Imaging},
  author    = {Oakden-Rayner, Luke and Dunnmon, Jared and Carneiro, Gustavo and R{\'e}, Christopher},
  booktitle = {Proceedings of the ACM Conference on Health, Inference, and Learning},
  pages     = {151--159},
  year      = {2020},
  doi       = {10.1145/3368555.3384468}
}

@article{sathitratanacheewin2018tb,
  title   = {Deep Learning for Automated Classification of Tuberculosis-Related Chest {X-Ray}: Dataset Distribution Shift Limits Diagnostic Performance Generalizability},
  author  = {Sathitratanacheewin, Seelwan and Sunanta, Peerapat and Pongpirul, Krit},
  journal = {Heliyon},
  volume  = {6},
  number  = {8},
  pages   = {e04614},
  year    = {2020},
  doi     = {10.1016/j.heliyon.2020.e04614}
}

@article{brown2023shortt,
  title   = {Detecting shortcut learning for fair medical {AI} using shortcut testing},
  author  = {Brown, Alexander and Tomasev, Nenad and Freyberg, Jan and Liu, Yuan and Karthikesalingam, Alan and Schrouff, Jessica},
  journal = {Nature Communications},
  volume  = {14},
  pages   = {4314},
  year    = {2023},
  doi     = {10.1038/s41467-023-39902-7}
}

@misc{pedersen2026probes,
  title         = {Look What the Probes Dragged In! Real-World Chest {X}-ray Shortcuts in {MedCLIP}},
  author        = {Pedersen, Nikolette and Sydendal, Regitze and Cheplygina, Veronika and Sourget, Th{\'e}o},
  year          = {2026},
  howpublished = {arXiv preprint arXiv:2608.12086}
}

@inproceedings{adebayo2022posthoc,
  title     = {Post hoc Explanations may be Ineffective for Detecting Unknown Spurious Correlation},
  author    = {Adebayo, Julius and Muelly, Michael and Abelson, Hal and Kim, Been},
  booktitle = {International Conference on Learning Representations},
  year      = {2022}
}

@inproceedings{belrose2023leace,
  title     = {{LEACE}: Perfect linear concept erasure in closed form},
  author    = {Belrose, Nora and Schneider-Joseph, David and Ravfogel, Shauli and Cotterell, Ryan and Raff, Edward and Biderman, Stella},
  booktitle = {Advances in Neural Information Processing Systems},
  volume    = {36},
  year      = {2023}
}

@inproceedings{kirichenko2023last,
  title     = {Last Layer Re-Training is Sufficient for Robustness to Spurious Correlations},
  author    = {Kirichenko, Polina and Izmailov, Pavel and Wilson, Andrew Gordon},
  booktitle = {International Conference on Learning Representations},
  year      = {2023}
}

@misc{cooke2025roentmod,
  title         = {{RoentMod}: A Synthetic Chest {X-Ray} Modification Model to Identify and Correct Image Interpretation Model Shortcuts},
  author        = {Cooke, Lauren H. and Jung, Matthias and Brendel, Jan M. and Kerkovits, Nora M. and Foldyna, Borek and Lu, Michael T. and Raghu, Vineet K.},
  year          = {2025},
  howpublished = {arXiv preprint arXiv:2509.08640}
}

@misc{rahbar2026site,
  title         = {Site Is Decodable Before Pretraining: Negative Controls for Probing Frozen Brain-{MRI} Foundation Models},
  author        = {Rahbar, Saman},
  year          = {2026},
  howpublished = {arXiv preprint arXiv:2608.10295}
}

@misc{jiang2026refit,
  title         = {Refit the Probe: Single-Direction Ablation Is Not a Necessity Test},
  author        = {Jiang, Yuhang},
  year          = {2026},
  howpublished = {arXiv preprint arXiv:2606.00926}
}

@misc{lu2026art,
  title         = {Association Restoration Test: Revealing Restorable Shortcuts after Unlearning},
  author        = {Lu, Amy and Ji, Changxiu},
  year          = {2026},
  howpublished = {arXiv preprint arXiv:2607.05726}
}

@misc{kina2026prevalence,
  title         = {Prevalence Calibration as Shortcut Mitigation},
  author        = {Kina, Mohamed Amine and Petersen, Eike},
  year          = {2026},
  howpublished = {arXiv preprint arXiv:2609.07922}
}

@article{hou2026malarianet,
  title   = {{MalariaNet}: A Microcontroller-Deployable Malaria-Microscopy Detector for Point-of-Care Biosensing Under Leakage-Free Evaluation},
  author  = {Hou, Mengdi and He, Gaoming and Liu, Zongchang and Huang, Jianbo and Zou, Heliang},
  journal = {Biosensors},
  volume  = {16},
  number  = {7},
  pages   = {358},
  year    = {2026},
  doi     = {10.3390/bios16070358}
}

@inproceedings{harvey2024similarity,
  title     = {What Representational Similarity Measures Imply about Decodable Information},
  author    = {Harvey, Sarah E. and Lipshutz, David and Williams, Alex H.},
  booktitle = {Proceedings of UniReps: the Second Edition of the Workshop on Unifying Representations in Neural Models},
  series    = {Proceedings of Machine Learning Research},
  volume    = {285},
  pages     = {140--151},
  year      = {2024}
}

@inproceedings{davari2023reliability,
  title     = {Reliability of {CKA} as a Similarity Measure in Deep Learning},
  author    = {Davari, MohammadReza and Horoi, Stefan and Natik, Amine and Lajoie, Guillaume and Wolf, Guy and Belilovsky, Eugene},
  booktitle = {International Conference on Learning Representations},
  year      = {2023}
}

@misc{dack2025datasetbias,
  title         = {Understanding Dataset Bias in Medical Imaging: A Case Study on Chest {X-rays}},
  author        = {Dack, Ethan and Dai, Chengliang},
  year          = {2025},
  howpublished = {arXiv preprint arXiv:2507.07722}
}

@inproceedings{he2016resnet,
  title     = {Deep Residual Learning for Image Recognition},
  author    = {He, Kaiming and Zhang, Xiangyu and Ren, Shaoqing and Sun, Jian},
  booktitle = {Proceedings of the IEEE Conference on Computer Vision and Pattern Recognition},
  pages     = {770--778},
  year      = {2016},
  doi       = {10.1109/CVPR.2016.90}
}

@inproceedings{huang2017densenet,
  title     = {Densely Connected Convolutional Networks},
  author    = {Huang, Gao and Liu, Zhuang and van der Maaten, Laurens and Weinberger, Kilian Q.},
  booktitle = {Proceedings of the IEEE Conference on Computer Vision and Pattern Recognition},
  pages     = {4700--4708},
  year      = {2017},
  doi       = {10.1109/CVPR.2017.243}
}

@article{oquab2024dinov2,
  title   = {{DINOv2}: Learning Robust Visual Features without Supervision},
  author  = {Oquab, Maxime and Darcet, Timoth{\'e}e and Moutakanni, Th{\'e}o and Vo, Huy and Szafraniec, Marc and Khalidov, Vasil and Fernandez, Pierre and Haziza, Daniel and Massa, Francisco and El-Nouby, Alaaeldin and others},
  journal = {Transactions on Machine Learning Research},
  year    = {2024}
}

@inproceedings{kornblith2019similarity,
  title     = {Similarity of Neural Network Representations Revisited},
  author    = {Kornblith, Simon and Norouzi, Mohammad and Lee, Honglak and Hinton, Geoffrey},
  booktitle = {Proceedings of the 36th International Conference on Machine Learning},
  series    = {Proceedings of Machine Learning Research},
  volume    = {97},
  pages     = {3519--3529},
  year      = {2019},
  publisher = {PMLR}
}

@article{pedregosa2011sklearn,
  title   = {Scikit-learn: Machine Learning in {P}ython},
  author  = {Pedregosa, Fabian and Varoquaux, Ga{\"e}l and Gramfort, Alexandre and Michel, Vincent and Thirion, Bertrand and Grisel, Olivier and Blondel, Mathieu and Prettenhofer, Peter and Weiss, Ron and Dubourg, Vincent and Vanderplas, Jake and Passos, Alexandre and Cournapeau, David and Brucher, Matthieu and Perrot, Matthieu and Duchesnay, {\'E}douard},
  journal = {Journal of Machine Learning Research},
  volume  = {12},
  pages   = {2825--2830},
  year    = {2011}
}

@article{cerami2012cbioportal,
  title   = {The {cBio} Cancer Genomics Portal: An Open Platform for Exploring Multidimensional Cancer Genomics Data},
  author  = {Cerami, Ethan and Gao, Jianjiong and Dogrusoz, Ugur and Gross, Benjamin E. and Sumer, Selcuk Onur and Aksoy, B{\"u}lent Arman and Jacobsen, Anders and Byrne, Caitlin J. and Heuer, Michael L. and Larsson, Erik and others},
  journal = {Cancer Discovery},
  volume  = {2},
  number  = {5},
  pages   = {401--404},
  year    = {2012},
  doi     = {10.1158/2159-8290.CD-12-0095}
}

@article{gao2013cbioportal,
  title   = {Integrative Analysis of Complex Cancer Genomics and Clinical Profiles Using the {cBioPortal}},
  author  = {Gao, Jianjiong and Aksoy, B{\"u}lent Arman and Dogrusoz, Ugur and Dresdner, Gideon and Gross, Benjamin and Sumer, S. Onur and Sun, Yichao and Jacobsen, Anders and Sinha, Rileen and Larsson, Erik and others},
  journal = {Science Signaling},
  volume  = {6},
  number  = {269},
  pages   = {pl1},
  year    = {2013},
  doi     = {10.1126/scisignal.2004088}
}

\appendix
\clearpage
\onecolumn
\section{Statements}
\paragraph{Data Availability.} All data are public and de-identified. The study uses Shenzhen and Montgomery chest radiographs \citep{jaeger2014montgomeryshenzhen}, the Belarus TB Portals collection \citep{rosenthal2017tbportals} (Kaggle mirror), RSNA Pneumonia Challenge normals \citep{shih2019rsna}, the TCGA lower-grade glioma and glioblastoma cohort \citep{ceccarelli2016glioma} via cBioPortal \citep{cerami2012cbioportal,gao2013cbioportal}, the NIH NLM malaria cell images \citep{rajaraman2018malaria}, and the Chinese Glioma Genome Atlas (CGGA) \citep{zhao2021cgga} as an external glioma cohort. No new data were collected.
\paragraph{IRB.} The study is a secondary analysis of public de-identified datasets and did not require IRB approval.

\section{Audit Procedure Figure}
\label{app:figure}
\begin{figure}[!htbp]
\centering
\begin{tikzpicture}[
node distance=4.5mm and 6mm,
stepbox/.style={rectangle, draw, rounded corners, align=center,
minimum height=8mm, minimum width=26mm, font=\scriptsize},
arr/.style={-{Latex[length=1.7mm]}, thick}
]
\node[stepbox] (a) {1. Candidate\\shortcut $s$};
\node[stepbox, right=of a] (b) {2. Stratify:\\concordant vs.\\discordant};
\node[stepbox, right=of b] (c) {3. Ablate $d_s$ vs.\ $d_r$\\(fixed, retrained,\\random null)};
\node[stepbox, right=of c] (d) {4. Verdict $\to$\\targeted follow-up};
\node[stepbox, right=of d] (e) {5. Calibrate on\\planted marker};
\draw[arr] (a) -- (b);
\draw[arr] (b) -- (c);
\draw[arr] (c) -- (d);
\draw[arr, dashed] (d) -- (e);
\end{tikzpicture}
\caption{The audit. Step~3 reports every ablation with the original head, a retrained head, and a random-direction null, step~4 selects the follow-up for each domain (Section~\ref{sec:results}), and step~5 calibrates the audit itself.}
\label{fig:pipeline}
\end{figure}
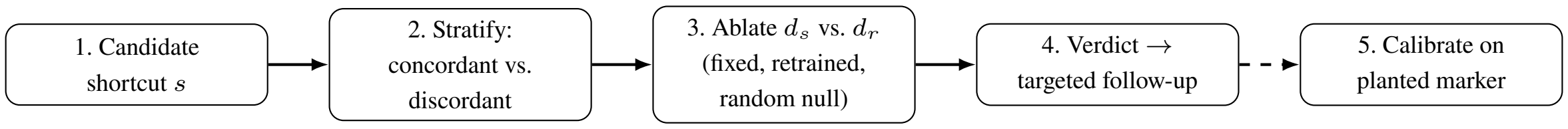

Figure~\ref{fig:pipeline} summarizes the five steps of the audit described in Section~\ref{sec:method}, from the candidate shortcut to the calibration.

\section{Literature Gaps, Supporting Findings, and Scope}
\label{app:search}
\paragraph{Gaps in the literature.} The gaps below are stated relative to the closest work identified in our search.
\begin{enumerate}[leftmargin=1.5em]
\item[G1.] \emph{No calibration of medical-imaging shortcut audits.} Shortcut tests, probes, and counterfactual edits have been used for chest radiographs \citep{jimenez2022detecting,pedersen2026probes,cooke2025roentmod,brown2023shortt}, and semi-synthetic testbeds exist for explanation methods \citep{adebayo2022posthoc}, but none measures the false-flag rate and detection power of a representation-level audit across shortcut strengths and encoders in medical imaging.
\item[G2.] \emph{No check of linear erasure with nonlinear probes for a label-coincident medical-imaging source confound.} Site or source signal has been removed by null-space projection in brain-MRI embeddings \citep{rahbar2026site}, and work on language-model interpretability shows that ablating a probe direction leaves the necessity of the information open \citep{jiang2026refit}. No radiograph study applies LEACE and INLP to a source confound that coincides with the label and then probes the residual with nonlinear models.
\item[G3.] \emph{No eraser transfer across encoders in medical imaging.} No study fits an eraser in one frozen medical-imaging encoder and tests it in another.
\item[G4.] \emph{No source-matched evaluation of a Belarus/RSNA-trained detector.} Dataset specificity of TB detectors is known \citep{sathitratanacheewin2018tb}, and source identification has been studied for other chest radiograph sets \citep{dack2025datasetbias}. No evaluation tests a detector built from Belarus TB Portals cases \citep{rosenthal2017tbportals} and RSNA normals \citep{shih2019rsna} on data where both classes share a source.
\item[G5.] \emph{No patient-state test apart from slide-disjoint splits in NIH malaria.} Slide-disjoint evaluation lowers reported accuracy \citep{hou2026malarianet}. No test asks whether uninfected cells carry patient infection status, or evaluates parasite-removed views under patient-grouped splits.
\item[G6.] \emph{No shortcut audit of grade in tabular IDH prediction.} The WHO classification defines IDH-based entities \citep{louis2021who}. No study audits grade as a shortcut for IDH prediction on TCGA and reports that ablating it collapses to a constant.
\item[G7.] \emph{No CKA check after erasing a known medical confound.} Centered kernel alignment (CKA) \citep{kornblith2019similarity} is interpreted through linear decoders \citep{harvey2024similarity} and has known reliability problems \citep{davari2023reliability}. No study reports CKA before and after erasing a known imaging confound.
\item[G8.] \emph{No functional-use control combined with a planted shortcut.} Restorability of shortcuts after unlearning is tested on natural-image and dermatology benchmarks \citep{lu2026art}, and calibration shifts under shortcuts are studied for chest drains \citep{kina2026prevalence}. Last-layer retraining can recover core features even when standard training encourages reliance on shortcuts \citep{kirichenko2023last}, which also motivates the retrained-head control. No audit reports a fixed head, a retrained head, and random-direction nulls for every ablation and also calibrates the procedure on a planted shortcut.
\end{enumerate}

\paragraph{Supporting findings.} The findings below support the four contributions of Section~\ref{sec:intro}, and each one names the gap that it addresses.
\begin{enumerate}[leftmargin=1.5em]
\item[F1.] We report the false-flag rate of the audit on a planted marker in medical images (0 of 20 splits at $\rho=0.5$ for each of three encoders, and 0 of 200 repetitions of the full audit for each of 21 encoder and marker combinations). We also report its detection power, with one-step flag rates of 0.80 to 1.00 at $\rho=0.7$ to $0.9$ for DINOv2 and ResNet-50 and 0.20 to 0.70 for XRV, and show that the LEACE criterion can miss a perfectly associated planted marker (XRV and DINOv2 at $\rho=1.0$) (G1).
\item[F2.] We evaluate a Belarus/RSNA-trained TB classifier on source-matched Shenzhen and Montgomery data, where it scored AUC 0.455 to 0.542 while within-source classification reached 0.844 to 0.903, and show that format harmonization raised the XRV value from 0.542 to 0.752 (G4).
\item[F3.] We show, for a medical-imaging source confound that coincides with the label, that LEACE and 200-round INLP leave source decodable by MLP (AUC 0.942 to 0.998) and HGB probes (0.850 to 1.000) in DINOv2, ResNet-50, and XRV features, with source-matched classification within 0.02 of its original AUC after LEACE (G2).
\item[F4.] We test eraser transport and head inheritance across frozen medical-imaging encoders, and report that source decodability by an MLP stays at 0.991 or above under every transported eraser (Appendix~\ref{app:transport}, G3).
\item[F5.] We report CKA before and after erasing a known imaging confound and find that CKA with the original encoder stays at 0.890 to 0.978 in the three main encoders while the linear source AUC falls to 0.449 to 0.535 (G7).
\item[F6.] We test, in NIH malaria cell images, whether uninfected cells from patients with an infected cell differ from uninfected cells of patients with none (AUC 0.621 to 0.690), whether patient infection status can be predicted from uninfected cells (AUC 0.948 to 0.953), and whether parasite-replaced views stay predictive under patient-grouped splits (AUC 0.952 to 0.977) (G5).
\item[F7.] We report that ablating WHO grade in TCGA tabular IDH prediction collapses predictions to a constant, and that the grade-excluded refit ranges from 0.563 to 0.812 across imputation choices (G6).
\item[F8.] We report every ablation with fixed-head, retrained-head, and random-direction controls and calibrate the procedure on a planted shortcut (G8).
\end{enumerate}

\paragraph{Scope.} The audit builds on established components (direction ablation, probing, LEACE, INLP, CKA, and marker planting) and on earlier reports of shortcuts in TB, malaria, and glioma data and of slide leakage in NIH malaria \citep{hou2026malarianet}, and it extends those reports with a calibrated, stratified procedure.

\FloatBarrier
\section{Procedure Details}
\label{app:protocol}
\paragraph{Data.} \emph{TB.} Belarus TB Portals cases (516 pulmonary-only, 532 with extrapulmonary disease), read as PNG files from the Kaggle mirror, and 8{,}851 RSNA normals form the training population. Shenzhen and Montgomery radiographs, in which TB and normals share an acquisition pipeline, form the source-matched evaluation. \emph{Glioma.} The TCGA table has 1{,}122 entries, of which 995 have a recorded IDH status and enter the analysis. The inputs are WHO grade, MGMT (O6-methylguanine-DNA methyltransferase), 1p/19q, and TERT (telomerase reverse transcriptase), and the last three are missing for 11.6\%, 2.1\%, and 67\% of patients. The concordant test set has 257 patients and the discordant set 141 (104 IDH-wildtype lower-grade, 37 IDH-mutant glioblastoma). Grade and IDH labels follow TCGA, which predates the 2021 WHO classification. Under the 2021 classification IDH-mutant tumors are no longer called glioblastoma and some IDH-wildtype lower-grade tumors count as glioblastoma. \emph{Malaria.} The data are NIH thin-smear cell images in 200 patient groups parsed from file names, with a median of 85.5 cells per group. In total, 150 groups contain at least one infected cell and contribute 10{,}364 uninfected cells, and the remaining 50 groups contribute 3{,}415. \emph{Patient-grouped} splits keep all cells of a patient in one fold, \emph{cell-level} splits assign cells to folds at random, and \emph{patient-level} AUC averages scores per patient.

\paragraph{Features.} All encoders are frozen and receive 224$\times$224 inputs. The TB experiments use the TorchXRayVision DenseNet-121 (XRV, 1024-d) with weights \texttt{densenet121-res224-all} \citep{cohen2022torchxrayvision}, torchvision ResNet-50 (\texttt{IMAGENET1K\_V1}, 2048-d), and DINOv2-small (\texttt{facebook/dinov2-small}, 384-d), and the additional analyses add RAD-DINO (\texttt{microsoft/rad-dino}, CLS token, 768-d) and BiomedCLIP (the image tower of \texttt{BiomedCLIP-PubMedBERT\_256-vit\_base\_patch16\_224}, 512-d). The malaria experiments use torchvision ResNet-50 and DenseNet-121, both with ImageNet weights (\texttt{IMAGENET1K\_V1}), together with DINOv2-small. Glioma uses the input variables directly. Harmonization applies histogram equalization followed by a JPEG quality-90 round trip to all TB sources before feature extraction, and the strong variant of Table~\ref{tab:x4} adds a Gaussian blur, resampling to 256 pixels, and JPEG quality 60.

\paragraph{Classifiers and probes.} Heads on encoder features, the glioma classifier used in the grade ablation, and all shortcut probes are logistic regressions. The glioma variants of Table~\ref{tab:e4} use a histogram gradient-boosting (HGB) classifier with 100 iterations and depth 3 when more than one input is present and logistic regression for a single input, and the missingness-only model uses an HGB classifier with 80 iterations. Source probes after erasure use logistic regression, an MLP with one hidden layer of 256 units and early stopping, and an HGB classifier with 150 iterations. The metadata-only TB baseline and the handcrafted malaria features also use an HGB classifier with 150 iterations. All models are implemented in scikit-learn \citep{pedregosa2011sklearn}. Erasers are fit on 60\% of the Belarus/RSNA images and probes are tested on the remaining 40\%. INLP refits a logistic probe and projects onto its null space in each of up to 200 rounds, whereas LEACE erases a binary concept in one closed-form step. Zero-variance feature columns are excluded from the fit and passed through, because including them lets the erased direction leak back into those columns in the 1024-d XRV features, which left a linear probe at AUC 0.997. In our diagnostic, 108 of the 1024 XRV columns had zero variance (covariance rank 916) and the largest standardized test value was 931 standard deviations, and LEACE on the full space left a linear probe at train AUC 1.000 although all class means were equal to $10^{-11}$. Dropping the dead columns gave train 0.509 and test 0.524, and clipping outliers made no difference. The diagnostic is consistent with the erased direction leaking into the dead columns at floating-point level and being re-amplified by the probe's standardization. The planted-marker runs apply LEACE after a 64-d PCA and are not affected.

\paragraph{Ablation.} For a unit direction $\hat d$ the ablated feature is $z-(z^\top\hat d)\hat d$. The shortcut direction $d_s$ is the weight vector of a logistic probe for $s$, the classifier direction $d_c$ is the weight vector of the logistic classifier, and the residual direction $d_r$ is $d_c$ minus its projection on $d_s$, normalized. Each ablation is evaluated with the original head (fixed) and with a head retrained on ablated features, and an empirical $p$-value is computed against covariance-matched random directions (200 for the fixed head and 30 for the retrained head). The number of seeds is 10 for TB, 10 for malaria, and 30 for glioma. We report the median of the per-seed $p$-values and a pooled $p$-value, which compares the seed-averaged accuracy change with the seed-averaged change of each random direction. Each random direction is a draw from a zero-mean Gaussian with the empirical covariance of the training features, normalized to unit length. Each seed uses a stratified 70/30 split of the samples (grouped by patient for malaria) with the seed as the random state, and the random directions of that seed are drawn from its training features. The empirical $p$-value is the number of random directions with an absolute accuracy change at least as large as the observed one, plus one, divided by the number of directions plus one.

\paragraph{Malaria shortcut and views.} The staining shortcut is a high-versus-low mean saturation split. The parasite region keeps the dilated mask pixels within a central square whose half-width is 35\% of the smaller image side. The RBC view replaces dilated mask pixels by the median color of the remaining cell pixels. The random crop is a circle of radius 35\% of the smaller image side, off-center, chosen from up to 50 candidates for least overlap with the dilated mask (mean overlap 1.2\%, 28.95\% of crops with any overlap). Grayscale is standardized within the cell, and the silhouette keeps only the cell outline. Handcrafted features are color statistics and size-and-shape statistics. Masks come from a per-cell adaptive threshold on the green channel (2.5 robust standard deviations below the cell median). The NIH release has no pixel annotations, and Table~\ref{tab:x6} therefore evaluates the masks indirectly against the infected and uninfected cell labels. Patient identifiers follow the patient number in the file name, which merges the two image sets of one patient taken with two microscopes and gives the 200 patients the dataset describes. Splitting by the 201 finer identifiers changes every AUC by 0.006 or less.

\paragraph{Planted marker.} A bright corner block with a soft gradient is added to Shenzhen and Montgomery radiographs with $P(\text{marker}\mid\text{TB})=\rho$ and $P(\text{marker}\mid\text{normal})=1-\rho$, which makes $\rho=0.5$ the no-association setting and $\rho=1$ perfect association. Features are reduced to a 64-d PCA space and the procedure is repeated over 20 splits per $\rho$. The one-step audit flags reliance when LEACE on the recovered marker direction raises AUC on marker-flipped test images by more than 0.02 and above the 95th percentile of the random-direction null gain. The full audit is run over 50 repetitions per $\rho$ with the criteria described in Section~\ref{sec:method}, and its false-flag rate is measured at $\rho=0.5$ over 200 repetitions per encoder and marker type, each a random 50/50 split of a 70\% subsample of the 800 planted radiographs (8{,}000 cell images for malaria, split by patient). The 50-repetition malaria runs of Table~\ref{tab:x3} use a random half of the 8{,}000 cells. The LEACE criterion compares against 30 covariance-matched random directions and the retrained-head criterion against 20, while the decodability and concordant-minus-flipped criteria use the lower bound of a bootstrap interval with 200 draws. The nonlinear escalation of the full audit uses a 64-unit MLP probe and 10 INLP rounds. A label-information criterion, reported in Tables~\ref{tab:x1} and~\ref{tab:x8} as a diagnostic, compares the label AUC of the shortcut-probe score with that of random directions. The shortcut tax is concordant AUC minus flipped AUC.

\paragraph{Statistics.} Bracketed ranges are 95\% intervals. Intervals are percentile bootstrap intervals over test images, or over patients in the patient-level tests, and exclude training variance. Intervals for malaria view AUCs resample cells, and intervals that resample patients are wider. The RBC-versus-random-crop comparison is a paired bootstrap over cells against an equivalence margin of $\pm0.02$ and gives 0.144 for ResNet-50, 0.137 for DenseNet-121, and 0.128 for DINOv2. A second analysis with size-balanced patient folds resamples whole patients (patient number grouping, 200 patients) and gives 0.142 [0.122, 0.162], 0.136 [0.115, 0.159], and 0.129 [0.109, 0.151], with every interval above the margin. Glioma refit estimates are means over 20 splits, and their intervals resample the discordant patients for the first split.

\FloatBarrier
\section{Index of Controls}
\label{app:index}
Table~\ref{tab:index} lists the controls of the audit with the tables and figures that report them.
\begin{table}[!htbp]
\centering\scriptsize\setlength{\tabcolsep}{2pt}
\caption{Controls and where they are reported.}
\label{tab:index}
\begin{tabular}{>{\raggedright\arraybackslash}p{0.38\columnwidth}>{\raggedright\arraybackslash}p{0.55\columnwidth}}
\toprule
Control & Location \\
\midrule
Retrained head, random-direction null & Table~\ref{tab:e3} \\
Planted-marker calibration & Section~\ref{sec:results}, Tables~\ref{tab:e6},~\ref{tab:e6b}, and~\ref{tab:e6c} \\
Source-matched TB transfer, metadata-only baseline & Table~\ref{tab:e1} \\
Linear, MLP, and HGB probes after erasure & Tables~\ref{tab:e2} and~\ref{tab:e2b}, Figure~\ref{fig:app}a \\
Harmonized TB variant & Tables~\ref{tab:e1} and~\ref{tab:e2} \\
Eraser transport, head inheritance, and CKA & Tables~\ref{tab:e7}, \ref{tab:e7b}, and~\ref{tab:e8} \\
Glioma refits, imputation variants, and label-permutation null & Tables~\ref{tab:e4} and~\ref{tab:e4b} \\
Glioma grade ablation & Tables~\ref{tab:e3} and~\ref{tab:e4c} \\
Patient-grouped malaria splits, three encoders & Table~\ref{tab:e5} \\
RBC and other views, mask overlap & Table~\ref{tab:e5}, Appendix~\ref{app:protocol} \\
Bystander and patient-identifiability tests & Tables~\ref{tab:e9}, \ref{tab:e5b}, \ref{tab:e9b}, and~\ref{tab:e9c} \\
Baselines, further markers, false-flag bound, and natural controls & Tables~\ref{tab:x2}, \ref{tab:x3}, \ref{tab:x7}, and~\ref{tab:x8} \\
Fine-tuned encoders, harmonization variants & Tables~\ref{tab:x1} and~\ref{tab:x4} \\
Glioma external cohort, malaria mask validation, and multiplicity & Tables~\ref{tab:x5}, \ref{tab:x6}, and~\ref{tab:x9} \\
\bottomrule
\end{tabular}
\end{table}

\FloatBarrier
\section{TB: Extended Results}
\label{app:tb}
\paragraph{Source-matched transfer.} Within-source classification is strong (Shenzhen 0.893 to 0.903 and Montgomery 0.844 to 0.903 across the three unharmonized encoders, Table~\ref{tab:e1}). Transfer between the source-matched datasets is partial, with Shenzhen to Montgomery at 0.627 to 0.736 and Montgomery to Shenzhen at 0.787 (DINOv2), 0.821 (ResNet-50), and 0.356 (XRV), the last of which is below chance. Standardizing each domain separately raises the XRV value to 0.823 and the reverse direction from 0.627 to 0.830, and a 64-d PCA raises them to 0.778 and 0.812, which is consistent with a shift in feature location and scale between the two datasets. The Belarus/RSNA-trained classifier scores 0.395 (DINOv2), 0.465 (ResNet-50), and 0.501 (XRV) on Shenzhen alone, and 0.569, 0.690, and 0.673 on Montgomery alone, which places most of the failure on Shenzhen. The cosine between the source direction and the direction of a classifier trained on source-matched data is 0.045, 0.030, and 0.002 for DINOv2, ResNet-50, and XRV, which is at or below the alignment expected between random directions in 384 to 2048 dimensions (0.02 to 0.05) and indicates that the two directions are nearly orthogonal.

\paragraph{Metadata and harmonization.} Image size and intensity statistics alone separate Belarus from RSNA at AUC 1.000 and predict TB within the source-matched data at 0.748 [0.713, 0.780]. Part of this within-source signal may reflect pathology that alters image intensity. Harmonization leaves source decodable (0.999) and raises the AUC of the Belarus/RSNA-trained XRV classifier on source-matched data from 0.542 to 0.752 (from 0.501 to 0.802 on Shenzhen and from 0.673 to 0.705 on Montgomery). Because harmonization changes format while population differences remain, the gain of 0.21 is consistent with a format contribution to the failure alongside a population difference.

\begin{figure}[!htbp]
\centering
\includegraphics[width=\textwidth]{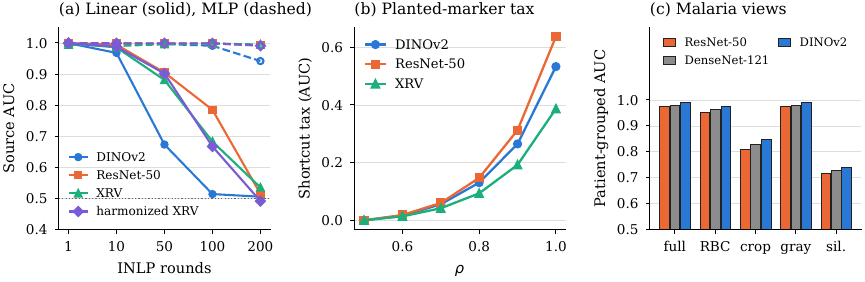}
\caption{(a)~Source AUC after INLP by number of rounds (linear probe solid, MLP probe dashed), for four feature sets. (b)~Planted-marker shortcut tax (concordant minus flipped AUC) by $\rho$. (c)~Malaria patient-grouped AUC for five views by encoder (chance 0.5). The parasite region is reported in Table~\ref{tab:e5}.}
\label{fig:app}
\end{figure}

\paragraph{Erasure.} LEACE reaches linear chance in one step (0.446 to 0.526 for the four feature sets). Among the reported round counts, INLP first reaches linear chance at 100 rounds for DINOv2 (0.514) and at 200 for ResNet-50 (0.515), XRV (0.535), and harmonized XRV (0.491) (Figure~\ref{fig:app}a, Table~\ref{tab:e2}). After 200 rounds MLP probes still reach 0.942 (DINOv2) and at least 0.991 for the others, and HGB probes reach 0.850 (DINOv2) and at least 0.991 for the others. Cross-validated TB classification within the source-matched data changes by at most 0.017 after LEACE (from 0.839 to 0.844 for DINOv2, 0.850 to 0.847 for ResNet-50, 0.808 to 0.825 for XRV, and 0.812 to 0.827 for harmonized XRV). Classification within the source-matched data therefore draws on information outside the linear source direction. In the two additional encoders, LEACE leaves the MLP probe at 0.998 (BiomedCLIP) and 1.000 (RAD-DINO). After 200 rounds of INLP the MLP and HGB probes reach 0.495 and 0.820 in BiomedCLIP and 0.984 and 0.906 in RAD-DINO (Table~\ref{tab:e2b}), which is consistent with the amount of detected residual source information depending on the probe family.

\paragraph{Extrapulmonary-involvement ablation.} The extrapulmonary direction is fit within TB-positive cases (group A versus group B), which limits the test to reliance on extrapulmonary involvement among cases. In TB XRV features, ablating this direction leaves positive-class accuracy near baseline but lowers normal accuracy from 0.998 to 0.894 ($p=0.01$ pooled over seeds and 0.05 as the median over seeds), and a retrained head restores 0.998 (Table~\ref{tab:e3}). One mechanism consistent with this pattern is a uniform logit shift, because removing the direction also removes its mean component, which moves the decision threshold, and a retrained head resets that threshold. In DINOv2 and ResNet-50 features, the same ablation leaves overall accuracy at 0.999 ($p>0.9$ for both). The residual ablation with a fixed head collapses predictions in every encoder, with positive-class accuracy at 0.000 in DINOv2 and at 0.231 and 0.330 in XRV, and normal-class accuracy at 0.000 in ResNet-50, while retrained heads return to 0.981 or above in every group. This recovery indicates that the ablated features retain the class information and that the fixed-head drop reflects the head's dependence on the removed direction.

\begin{table}[!htbp]\centering\scriptsize\setlength{\tabcolsep}{2.2pt}
\caption{TB source-matched evaluation (AUC with 95\% bootstrap interval over test images). Metadata (image size and intensity statistics) alone separate Belarus from RSNA at AUC 1.000 and predict TB within Shenzhen and Montgomery at AUC 0.748 [0.713, 0.780].}\label{tab:e1}
\begin{adjustbox}{max width=\linewidth}\begin{tabular}{lcccc}\toprule Test & DINOv2 & ResNet-50 & XRV & harmonized XRV\\\midrule
Source probe, Belarus vs.\ RSNA & 1.000 [1.000, 1.000] & 1.000 [1.000, 1.000] & 0.999 [0.999, 1.000] & 0.999 [0.999, 1.000]\\
Within Shenzhen (CV) & 0.893 [0.869, 0.916] & 0.897 [0.873, 0.920] & 0.903 [0.879, 0.925] & 0.930 [0.910, 0.948]\\
Within Montgomery (CV) & 0.844 [0.775, 0.906] & 0.870 [0.809, 0.922] & 0.903 [0.840, 0.954] & 0.898 [0.829, 0.951]\\
Shenzhen $\to$ Montgomery & 0.736 [0.652, 0.820] & 0.719 [0.624, 0.802] & 0.627 [0.526, 0.720] & 0.548 [0.445, 0.644]\\
Montgomery $\to$ Shenzhen & 0.787 [0.753, 0.820] & 0.821 [0.791, 0.851] & 0.356 [0.318, 0.398] & 0.608 [0.567, 0.651]\\
Belarus/RSNA $\to$ Shenzhen+Montgomery & 0.455 [0.417, 0.499] & 0.511 [0.471, 0.552] & 0.542 [0.503, 0.584] & 0.752 [0.715, 0.785]\\
Belarus/RSNA $\to$ Shenzhen & 0.395 [0.350, 0.436] & 0.465 [0.418, 0.507] & 0.501 [0.455, 0.545] & 0.802 [0.767, 0.835]\\
Belarus/RSNA $\to$ Montgomery & 0.569 [0.466, 0.670] & 0.690 [0.598, 0.779] & 0.673 [0.573, 0.762] & 0.705 [0.609, 0.792]\\
Cosine(source dir., matched detector dir.) & 0.045 & 0.030 & 0.002 & 0.001\\
\bottomrule\end{tabular}\end{adjustbox}\end{table}

\begin{table}[!htbp]\centering\scriptsize\setlength{\tabcolsep}{1.8pt}
\caption{Held-out source AUC after erasure (linear / MLP / HGB probes) and matched-data TB detection AUC (cross-validated on Shenzhen+Montgomery, ``det.''). Erasers are fit on 60\% of the Belarus/RSNA images and probes are tested on the remaining 40\%. Matched-data AUC is reported for None, LEACE, and INLP 50.}\label{tab:e2}
\begin{adjustbox}{max width=\linewidth}\begin{tabular}{lccc cccc cccc cccc c}\toprule
 & \multicolumn{4}{c}{DINOv2} & \multicolumn{4}{c}{ResNet-50} & \multicolumn{4}{c}{XRV} & \multicolumn{4}{c}{harmonized XRV}\\
Eraser & lin. & MLP & HGB & det. & lin. & MLP & HGB & det. & lin. & MLP & HGB & det. & lin. & MLP & HGB & det.\\\midrule
None & 1.000 & 1.000 & 1.000 & 0.839 & 1.000 & 1.000 & 0.999 & 0.850 & 0.999 & 0.999 & 1.000 & 0.808 & 0.999 & 0.999 & 1.000 & 0.812\\
LEACE & 0.512 & 0.998 & 0.983 & 0.844 & 0.446 & 0.997 & 0.995 & 0.847 & 0.526 & 0.989 & 1.000 & 0.825 & 0.470 & 0.998 & 1.000 & 0.827\\
INLP 1 & 0.999 & 0.999 & 0.999 & n/a & 0.999 & 1.000 & 0.999 & n/a & 0.999 & 0.994 & 0.990 & n/a & 0.999 & 0.999 & 0.992 & n/a\\
INLP 10 & 0.968 & 0.998 & 0.989 & n/a & 0.994 & 0.999 & 0.999 & n/a & 0.986 & 0.990 & 1.000 & n/a & 0.988 & 0.999 & 1.000 & n/a\\
INLP 50 & 0.673 & 0.996 & 0.976 & 0.831 & 0.905 & 0.999 & 0.998 & 0.854 & 0.881 & 0.996 & 1.000 & 0.827 & 0.902 & 0.999 & 1.000 & 0.829\\
INLP 100 & 0.514 & 0.991 & 0.959 & n/a & 0.785 & 0.999 & 0.998 & n/a & 0.683 & 0.998 & 1.000 & n/a & 0.667 & 0.999 & 1.000 & n/a\\
INLP 200 & 0.505 & 0.942 & 0.850 & n/a & 0.515 & 0.992 & 0.991 & n/a & 0.535 & 0.995 & 0.999 & n/a & 0.491 & 0.991 & 0.995 & n/a\\
\bottomrule\end{tabular}\end{adjustbox}\end{table}

\begin{table}[!htbp]\centering\scriptsize\setlength{\tabcolsep}{2.2pt}
\caption{Held-out source AUC after erasure (linear / MLP / HGB probes) and matched-data TB detection AUC (``det.'') for the two additional encoders, with the same erasers and probes as Table~\ref{tab:e2}.}\label{tab:e2b}
\begin{adjustbox}{max width=\linewidth}\begin{tabular}{lccc cccc c}\toprule
 & \multicolumn{4}{c}{RAD-DINO} & \multicolumn{4}{c}{BiomedCLIP}\\
Eraser & lin. & MLP & HGB & det. & lin. & MLP & HGB & det.\\\midrule
None & 1.000 & 1.000 & 0.999 & 0.959 & 1.000 & 0.999 & 0.999 & 0.868\\
LEACE & 0.493 & 1.000 & 0.995 & 0.939 & 0.474 & 0.998 & 0.994 & 0.869\\
INLP 1 & 0.999 & 1.000 & 0.996 & n/a & 0.997 & 0.998 & 0.997 & n/a\\
INLP 10 & 0.933 & 0.997 & 0.986 & n/a & 0.969 & 0.998 & 0.992 & n/a\\
INLP 50 & 0.535 & 0.999 & 0.986 & 0.941 & 0.521 & 0.990 & 0.978 & 0.844\\
INLP 100 & 0.479 & 0.998 & 0.966 & n/a & 0.500 & 0.776 & 0.848 & n/a\\
INLP 200 & 0.526 & 0.984 & 0.906 & n/a & 0.526 & 0.495 & 0.820 & n/a\\
\bottomrule\end{tabular}\end{adjustbox}\end{table}

\begin{table}[!htbp]\centering\scriptsize\setlength{\tabcolsep}{2.2pt}
\caption{Ablation controls, accuracy. Parentheses show the median over seeds of the per-seed empirical $p=(1+k)/(N+1)$, where $k$ of $N$ covariance-matched random directions change accuracy at least as much as the ablation. Fixed-head columns use $N=200$ (smallest attainable value 0.005, shown as $<$0.005) and retrained-head columns use $N=30$ (smallest attainable value 0.032). Seeds: 10 for TB and malaria, 30 for glioma. Malaria shortcut is high vs.\ low mean saturation. Single-class rows are read together with the All rows. TB uses the extrapulmonary direction fit within TB-positive cases. GBM denotes glioblastoma, LGG lower-grade glioma, and wt wildtype.}\label{tab:e3}
\begin{adjustbox}{max width=\linewidth}\begin{tabular}{llccccc}\toprule Domain & Cell & Baseline & Shortcut, fixed head & Shortcut, retrained & Residual, fixed head & Residual, retrained\\\midrule
TB XRV & Group A positives & 0.992 & 0.989 (0.90) & 0.991 (1.00) & 0.231 ($<$0.005) & 0.987 (0.82)\\
TB XRV & Group B positives & 0.986 & 0.986 (0.66) & 0.987 (1.00) & 0.330 ($<$0.005) & 0.983 (0.45)\\
TB XRV & Normals & 0.998 & 0.894 (0.05) & 0.998 (0.76) & 0.196 ($<$0.005) & 0.998 (0.60)\\
TB XRV & All & 0.997 & 0.904 (0.05) & 0.997 (0.85) & 0.205 ($<$0.005) & 0.996 (0.26)\\
TB DINOv2 & Group A positives & 0.997 & 0.996 (1.00) & 0.998 (1.00) & 0.000 ($<$0.005) & 0.983 (0.08)\\
TB DINOv2 & Group B positives & 0.994 & 0.994 (1.00) & 0.994 (1.00) & 0.000 ($<$0.005) & 0.981 (0.05)\\
TB DINOv2 & Normals & 0.999 & 0.999 (1.00) & 0.999 (1.00) & 1.000 (0.53) & 0.997 (0.03)\\
TB DINOv2 & All & 0.999 & 0.999 (0.95) & 0.999 (1.00) & 0.894 (0.01) & 0.996 (0.03)\\
TB ResNet-50 & Group A positives & 0.995 & 0.995 (1.00) & 0.995 (1.00) & 1.000 (0.74) & 0.994 (0.53)\\
TB ResNet-50 & Group B positives & 0.991 & 0.991 (1.00) & 0.990 (0.90) & 1.000 (0.77) & 0.991 (0.89)\\
TB ResNet-50 & Normals & 1.000 & 1.000 (1.00) & 1.000 (1.00) & 0.000 ($<$0.005) & 0.999 (0.19)\\
TB ResNet-50 & All & 0.999 & 0.999 (1.00) & 0.999 (1.00) & 0.106 ($<$0.005) & 0.998 (0.50)\\
Malaria full & All & 0.926 & 0.926 (0.93) & 0.926 (0.77) & 0.514 (0.01) & 0.929 (0.03)\\
Malaria full & Parasitized & 0.916 & 0.916 (0.98) & 0.916 (0.65) & 0.477 (0.11) & 0.919 (0.03)\\
Malaria full & Uninfected & 0.937 & 0.936 (0.96) & 0.937 (0.84) & 0.545 (0.25) & 0.940 (0.13)\\
Malaria RBC & All & 0.883 & 0.878 (0.85) & 0.883 (0.89) & 0.540 (0.04) & 0.886 (0.05)\\
Malaria RBC & Parasitized & 0.865 & 0.873 (0.90) & 0.864 (0.92) & 0.711 (0.25) & 0.868 (0.05)\\
Malaria RBC & Uninfected & 0.903 & 0.885 (0.94) & 0.903 (0.60) & 0.350 (0.08) & 0.905 (0.05)\\
Glioma & Concordant & 1.000 & 0.490 (0.10) & 0.805 (0.10) & 0.490 (0.10) & 0.805 (0.10)\\
Glioma & Discordant IDH-wt LGG & 0.000 & 0.000 (1.00) & 0.654 (0.06) & 0.000 (1.00) & 0.654 (0.06)\\
Glioma & Discordant IDH-mut GBM & 0.000 & 1.000 (0.06) & 0.622 (0.03) & 1.000 (0.06) & 0.622 (0.03)\\
\bottomrule\end{tabular}\end{adjustbox}\end{table}

\FloatBarrier
\section{Glioma: Extended Results}
\label{app:glioma}
\paragraph{Grade ablation.} The grade direction has cosine 1.00 with the classifier direction (Table~\ref{tab:e4c}). The residual direction is therefore a zero vector, the residual columns of Table~\ref{tab:e3} repeat the shortcut columns, and ablating the grade direction removes the only input that the fitted classifier uses. The ablated classifier predicts IDH-mutant for all 398 test patients. Accuracy on the concordant set (0.490) is below the 0.510 obtained by predicting all-wildtype, and the accuracy of 1.000 on IDH-mutant glioblastoma follows from the constant IDH-mutant prediction. A head retrained on the ablated features reaches 0.805, 0.654, and 0.622 on the concordant, IDH-wildtype lower-grade, and IDH-mutant glioblastoma groups (Table~\ref{tab:e3}).

\paragraph{Refits without grade.} Across the variants in Table~\ref{tab:e4}, the refit with zero imputation reaches discordant AUC 0.738 and median imputation 0.812. Median imputation with missingness flags averages 0.563 over 20 splits, and the refit from the first split, on which the interval is computed, gives 0.502 [0.394, 0.596]. The size of the refit signal therefore varies with the treatment of missing values. Dropping 1p/19q lowers it to 0.624 and dropping 1p/19q and TERT gives 0.638, identical to the MGMT-only model because MGMT is then the only input. TERT alone is below chance on the discordant set (0.336), and 1p/19q alone is 0.527. The label-permutation null means are 0.422 to 0.528, with SDs of 0.13 to 0.29 across splits (0.03 for 1p/19q alone, a single sparse feature), because each permuted-label model is scored on 141 discordant patients and its AUC varies widely around 0.5. With 20 splits the means stay within two standard errors of 0.5 (largest $|z|=1.95$ for median imputation with missingness flags, with mean 0.422, SD 0.179, and SE 0.040). Because the variants share the same splits and permutation seeds, their null means are read jointly. Missingness indicators alone predict IDH at 0.666 [0.631, 0.699] (Table~\ref{tab:e4b}), which is consistent with part of any refit signal coming from which assays were run.

\paragraph{Stratified by grade.} With grade held constant within a stratum, the refit reaches 0.891 [0.855, 0.925] in lower-grade glioma and 0.606 [0.509, 0.704] in glioblastoma, and without 1p/19q and TERT 0.750 and 0.604. The within-glioblastoma signal is therefore weak, and part of the within-lower-grade value is definitional, because 1p/19q co-deletion implies IDH mutation in the WHO classification \citep{louis2021who}. This also makes part of the grade-independent signal in the main text definitional.

\begin{table}[!htbp]\centering\scriptsize\setlength{\tabcolsep}{2.2pt}
\caption{Glioma refits. Concordant AUC, discordant AUC, and the label-permutation null are means over 20 splits, and brackets give the 95\% bootstrap interval over discordant patients for a single split.}\label{tab:e4}
\begin{adjustbox}{max width=\linewidth}\begin{tabular}{lccc}\toprule Variant & Conc. AUC & Disc. AUC & Perm.\ null\\\midrule
full (with grade) & 1.000 & 0.000 [0.000, 0.000] & 0.476\\
no grade, zero-impute & 0.877 & 0.738 [0.649, 0.823] & 0.452\\
no grade, median-impute & 0.806 & 0.812 [0.736, 0.888] & 0.428\\
no grade, median+missing flags & 0.948 & 0.563 [0.394, 0.596] & 0.422\\
no grade, no 1p/19q & 0.834 & 0.624 [0.544, 0.716] & 0.464\\
no grade, no 1p/19q, no TERT & 0.809 & 0.638 [0.548, 0.723] & 0.528\\
1p/19q only & 0.698 & 0.527 [0.500, 0.566] & 0.500\\
TERT only & 0.581 & 0.336 [0.284, 0.387] & 0.484\\
MGMT only & 0.809 & 0.638 [0.548, 0.723] & 0.528\\
\bottomrule\end{tabular}\end{adjustbox}\end{table}

\begin{table}[!htbp]\centering\scriptsize\setlength{\tabcolsep}{2.2pt}
\caption{Glioma robustness. Cross-validated AUC with 95\% bootstrap interval for grade-stratified refits (GBM denotes glioblastoma, LGG lower-grade glioma) and for missingness indicators alone.}\label{tab:e4b}
\begin{adjustbox}{max width=\linewidth}\begin{tabular}{lc}\toprule Setting & AUC [95\% CI]\\\midrule
no grade, zero-impute $\mid$ LGG only & 0.891 [0.855, 0.925]\\
no grade, zero-impute $\mid$ GBM only & 0.606 [0.509, 0.704]\\
no grade, no 1p/19q, no TERT $\mid$ LGG only & 0.750 [0.686, 0.808]\\
no grade, no 1p/19q, no TERT $\mid$ GBM only & 0.604 [0.510, 0.703]\\
Missingness indicators only & 0.666 [0.631, 0.699]\\
\bottomrule\end{tabular}\end{adjustbox}\end{table}

\begin{table}[!htbp]\centering\scriptsize\setlength{\tabcolsep}{2.2pt}
\caption{Glioma grade ablation: fraction predicted IDH-mutant (accuracy in parentheses) per test subgroup. The ablated classifier predicts IDH-mutant for everyone. Majority-class accuracy on the concordant set is 0.510. Cosine between the grade direction and the classifier direction: 1.00.}\label{tab:e4c}
\begin{adjustbox}{max width=\linewidth}\begin{tabular}{lccc}\toprule Subgroup & $n$ & Baseline & Grade ablated\\\midrule
Concordant & 257 & 0.490 (1.000) & 1.000 (0.490)\\
Disc.\ IDH-wt LGG & 104 & 1.000 (0.000) & 1.000 (0.000)\\
Disc.\ IDH-mut GBM & 37 & 0.000 (0.000) & 1.000 (1.000)\\
\bottomrule\end{tabular}\end{adjustbox}\end{table}

\FloatBarrier
\section{Malaria: Extended Results}
\label{app:malaria}
\paragraph{Splitting.} Patient-grouped AUC is 0.002 to 0.005 below cell-level AUC for the full image and 0.002 to 0.036 below it across all views (Table~\ref{tab:e5}). In total, 25.0\% of patient groups, holding 12.4\% of cells, contain a single class. These groups offer no within-patient contrast, which means that for them patient identity and label coincide.

\paragraph{Views.} Across the three encoders the full image reaches 0.976 to 0.991, grayscale 0.974 to 0.989, the RBC view 0.952 to 0.977, the parasite region alone 0.900 to 0.929, the random crop 0.808 to 0.849, and the silhouette 0.717 to 0.741 (Table~\ref{tab:e5} and Figure~\ref{fig:app}c). Size-and-shape features alone reach 0.575 to 0.577, color-only features 0.969 to 0.970, and all handcrafted features except the parasite fraction 0.971 to 0.972. The RBC view minus the random crop is 0.144 for ResNet-50, 0.137 for DenseNet-121, and 0.128 for DINOv2, each with an interval that excludes the $\pm0.02$ equivalence margin. With a mean mask overlap of 1.2\%, the random crop contains few parasite pixels. The two views differ in area, position, and content, and the gap can also reflect the flat patch or residual parasite pixels in the RBC view.

\paragraph{Staining ablation.} A saturation-defined staining direction ablated with a fixed head leaves ResNet-50 accuracy at 0.926 against 0.926 at baseline ($p>0.9$), and in the RBC view at 0.878 against 0.883 ($p>0.8$) (Table~\ref{tab:e3}). The residual ablation with a fixed head reduces accuracy to 0.514 and 0.540 and a retrained head returns it to 0.929 and 0.886. A direction defined by saturation is one proxy for staining, and other stain properties may still contribute.

\paragraph{Patient state.} Uninfected cells from patients with at least one infected cell (bystander cells, 10{,}364 cells from 150 patients) have higher infected scores than uninfected cells from the 50 patients with none (uninfected-patient cells, 3{,}415 cells), with AUC 0.621 to 0.690 for full-image features and 0.524 to 0.532 for the parasite region (Table~\ref{tab:e9}). In ResNet-50 the false-positive rate is 0.068 for bystander cells and 0.038 for uninfected-patient cells (Table~\ref{tab:e9b}). Patient infection status can be predicted from uninfected cells alone at patient-level AUC 0.948 to 0.953 for full-image features, and a probe identifies the source patient among 200 at top-1 accuracy 0.497 to 0.586 for full images and 0.491 to 0.588 for the RBC view, against a chance of 0.005 (Table~\ref{tab:e5b}). The silhouette alone identifies the patient at 0.068 to 0.092, more than ten times chance. In ResNet-50 the bystander excess false-positive rate (bystander minus uninfected-patient) is 0.144 for the random crop and 0.180 for the silhouette against 0.030 for the full image (Table~\ref{tab:e9c}). The patient-state cue therefore extends to views with few or no parasite pixels. In the parasite region it is weak for single cells (cell-level status AUC 0.513 to 0.557, Table~\ref{tab:e9c}) and appears after scores are averaged per patient (0.813 to 0.886, Table~\ref{tab:e9}). This pattern is consistent with slide-level or patient-level appearance shared by all cells of a patient, which cell-level splitting leaks between folds and which slide metadata would allow a future study to separate. Unannotated parasites or infection-related morphology in uninfected cells could also produce the same pattern.

\begin{table}[!htbp]\centering\scriptsize\setlength{\tabcolsep}{2.2pt}
\caption{Malaria, patient-grouped (5-fold, 200 groups) and cell-level cross-validated AUC with 95\% intervals. RBC view minus random crop (patient-grouped, paired bootstrap): ResNet-50 0.144 [0.139, 0.148], DenseNet-121 0.137 [0.132, 0.141], DINOv2 0.128 [0.123, 0.132]. All three differences exceed the $\pm0.02$ equivalence margin. Intervals resample cells, and patient-resampled intervals are 0.142 [0.122, 0.162], 0.136 [0.115, 0.159] and 0.129 [0.109, 0.151].}\label{tab:e5}
\begin{adjustbox}{max width=\linewidth}\begin{tabular}{lcccccc}\toprule & \multicolumn{3}{c}{Patient-grouped} & \multicolumn{3}{c}{Cell-level}\\
View & ResNet-50 & DenseNet-121 & DINOv2 & ResNet-50 & DenseNet-121 & DINOv2\\\midrule
Full image & 0.976 [0.975, 0.978] & 0.981 [0.980, 0.982] & 0.991 [0.990, 0.992] & 0.982 [0.980, 0.983] & 0.986 [0.985, 0.987] & 0.993 [0.992, 0.993]\\
Parasite region & 0.900 [0.897, 0.905] & 0.919 [0.916, 0.923] & 0.929 [0.926, 0.932] & 0.907 [0.903, 0.911] & 0.926 [0.923, 0.929] & 0.936 [0.934, 0.940]\\
RBC view & 0.952 [0.949, 0.954] & 0.965 [0.963, 0.967] & 0.977 [0.975, 0.978] & 0.964 [0.963, 0.966] & 0.974 [0.972, 0.975] & 0.982 [0.980, 0.983]\\
Random crop & 0.808 [0.803, 0.813] & 0.829 [0.824, 0.834] & 0.849 [0.845, 0.854] & 0.844 [0.839, 0.849] & 0.860 [0.855, 0.864] & 0.874 [0.870, 0.877]\\
Grayscale & 0.974 [0.972, 0.976] & 0.980 [0.978, 0.981] & 0.989 [0.988, 0.990] & 0.978 [0.977, 0.980] & 0.984 [0.983, 0.985] & 0.991 [0.990, 0.992]\\
Silhouette & 0.717 [0.711, 0.723] & 0.727 [0.720, 0.732] & 0.741 [0.735, 0.747] & 0.726 [0.720, 0.731] & 0.737 [0.731, 0.743] & 0.751 [0.745, 0.756]\\
Color-only features & 0.970 [0.968, 0.971] & 0.969 [0.968, 0.971] & 0.969 [0.968, 0.971] & 0.983 [0.982, 0.984] & 0.983 [0.982, 0.984] & 0.983 [0.982, 0.984]\\
Size and shape only & 0.576 [0.569, 0.583] & 0.575 [0.569, 0.583] & 0.577 [0.570, 0.584] & 0.587 [0.581, 0.594] & 0.587 [0.580, 0.593] & 0.587 [0.580, 0.593]\\
All handcrafted, no parasite fraction & 0.972 [0.970, 0.974] & 0.972 [0.970, 0.974] & 0.971 [0.970, 0.973] & 0.985 [0.984, 0.986] & 0.985 [0.983, 0.986] & 0.985 [0.984, 0.986]\\
\bottomrule\end{tabular}\end{adjustbox}\end{table}

\begin{table}[!htbp]\centering\scriptsize\setlength{\tabcolsep}{2.2pt}
\caption{Malaria patient-state test. (i)~AUC separating uninfected cells of patients with at least one infected cell (10{,}364 cells) from uninfected cells of patients with none (3{,}415 cells), using the infected-vs.-uninfected score of a patient-held-out classifier. (ii)~Patient-level AUC for predicting whether a patient has any infected cell from uninfected cells alone (scores averaged per patient, 95\% cluster bootstrap over patients).}\label{tab:e9}
\begin{adjustbox}{max width=\linewidth}\begin{tabular}{lcccccc}\toprule & \multicolumn{3}{c}{(i) Bystander vs.\ uninfected-patient AUC} & \multicolumn{3}{c}{(ii) Patient-level status AUC}\\
View & ResNet-50 & DenseNet-121 & DINOv2 & ResNet-50 & DenseNet-121 & DINOv2\\\midrule
Full & 0.649 & 0.690 & 0.621 & 0.953 [0.906, 0.988] & 0.949 [0.903, 0.984] & 0.948 [0.901, 0.986]\\
Parasite & 0.524 & 0.529 & 0.532 & 0.813 [0.739, 0.884] & 0.871 [0.808, 0.928] & 0.886 [0.826, 0.939]\\
RBC & 0.677 & 0.691 & 0.659 & 0.951 [0.905, 0.987] & 0.947 [0.901, 0.982] & 0.948 [0.904, 0.985]\\
Random crop & 0.671 & 0.694 & 0.704 & 0.921 [0.871, 0.970] & 0.934 [0.884, 0.975] & 0.940 [0.892, 0.983]\\
Gray & 0.566 & 0.585 & 0.613 & 0.948 [0.915, 0.980] & 0.953 [0.917, 0.985] & 0.926 [0.879, 0.971]\\
Silhouette & 0.642 & 0.663 & 0.659 & 0.886 [0.827, 0.946] & 0.878 [0.812, 0.941] & 0.861 [0.798, 0.926]\\
\bottomrule\end{tabular}\end{adjustbox}\end{table}

\begin{table}[!htbp]\centering\scriptsize\setlength{\tabcolsep}{2.2pt}
\caption{Malaria patient-identifiability probe: top-1 accuracy of identifying the source patient among 200 from a held-out cell (chance 0.005).}\label{tab:e5b}
\begin{adjustbox}{max width=\linewidth}\begin{tabular}{lccc}\toprule View & ResNet-50 & DenseNet-121 & DINOv2\\\midrule
Full image & 0.497 & 0.586 & 0.577\\
RBC view & 0.491 & 0.588 & 0.573\\
Random crop & 0.334 & 0.367 & 0.427\\
Grayscale & 0.332 & 0.398 & 0.399\\
Silhouette & 0.068 & 0.076 & 0.092\\
\bottomrule\end{tabular}\end{adjustbox}\end{table}

\begin{table}[!htbp]\centering\scriptsize\setlength{\tabcolsep}{2.2pt}
\caption{Malaria bystander test, full-image features. False-positive rate of the infected-vs.-uninfected classifier on uninfected cells from patients with (bystander) and without an infected cell (uninfected patient), and cell-level AUC of predicting patient status from uninfected cells. 200 patients, 150 with an infected cell.}\label{tab:e9b}
\begin{adjustbox}{max width=\linewidth}\begin{tabular}{lccc}\toprule Quantity & ResNet-50 & DenseNet-121 & DINOv2\\\midrule
FPR, bystander & 0.068 & 0.056 & 0.040\\
FPR, uninfected patient & 0.038 & 0.028 & 0.023\\
Cell-level status AUC & 0.885 & 0.901 & 0.906\\
\bottomrule\end{tabular}\end{adjustbox}\end{table}

\begin{table}[!htbp]\centering\scriptsize\setlength{\tabcolsep}{2.2pt}
\caption{Malaria bystander test for every view: false-positive rate of the infected-vs.-uninfected classifier on uninfected cells from patients with an infected cell (bystander) and from patients with none (uninfected patient), and cell-level AUC of predicting patient status from uninfected cells.}\label{tab:e9c}
\begin{adjustbox}{max width=\linewidth}\begin{tabular}{lccccccccc}\toprule & \multicolumn{3}{c}{FPR bystander} & \multicolumn{3}{c}{FPR uninfected patient} & \multicolumn{3}{c}{Cell-level status AUC}\\
View & ResNet-50 & DenseNet-121 & DINOv2 & ResNet-50 & DenseNet-121 & DINOv2 & ResNet-50 & DenseNet-121 & DINOv2\\\midrule
Full & 0.068 & 0.056 & 0.040 & 0.038 & 0.028 & 0.023 & 0.885 & 0.901 & 0.906\\
Parasite & 0.077 & 0.067 & 0.060 & 0.072 & 0.062 & 0.047 & 0.513 & 0.528 & 0.557\\
RBC & 0.106 & 0.085 & 0.071 & 0.050 & 0.040 & 0.033 & 0.883 & 0.900 & 0.906\\
Random crop & 0.251 & 0.232 & 0.192 & 0.107 & 0.088 & 0.077 & 0.846 & 0.880 & 0.897\\
Gray & 0.075 & 0.059 & 0.043 & 0.049 & 0.038 & 0.025 & 0.834 & 0.873 & 0.851\\
Silhouette & 0.368 & 0.367 & 0.353 & 0.189 & 0.165 & 0.159 & 0.714 & 0.744 & 0.746\\
\bottomrule\end{tabular}\end{adjustbox}\end{table}

\FloatBarrier
\section{Planted Marker: Extended Results}
\label{app:planted}
The flag rate is 0.00 at $\rho=0.5$ for all three encoders (Table~\ref{tab:e6}). For DINOv2 it is 0.10, 0.80, 1.00, 1.00, and 0.25 for $\rho=0.6$ to $1.0$, for ResNet-50 0.10, 0.95, 1.00, 1.00, and 0.85, and for XRV 0.00, 0.20, 0.55, 0.70, and 0.00. The shortcut tax rises with $\rho$ for all encoders (Figure~\ref{fig:app}b) and is smaller for XRV (0.387 at $\rho=1.0$ against 0.533 and 0.637). The recovered direction has cosine 0.64 to 0.72 with the planted direction for DINOv2 and for ResNet-50, and 0.30 to 0.34 for XRV, where it is only weakly aligned with the marker.

At $\rho=1.0$ the planted marker is perfectly associated with the label by construction. Erasing it therefore leaves a retrained head near chance on marker-flipped test images (AUC 0.522 for DINOv2, 0.458 for ResNet-50, and 0.480 for XRV). For XRV the LEACE gain at $\rho=1.0$ is negative ($-0.224$, Table~\ref{tab:e6b}), which is why the flag rate falls to 0.00 there, and for DINOv2 it is 0.002 with flag rate 0.25. The one-step LEACE criterion therefore loses sensitivity at $\rho=1.0$. The retrained-head criterion of the full audit flagged all 50 repetitions at $\rho=1.0$ for each encoder (Table~\ref{tab:e6c}), because erasing the marker direction also removes the linear disease signal when marker and label coincide. After LEACE the marker presence AUC from the residual is near 0.5 (0.507 for ResNet-50 at $\rho=0.7$, Table~\ref{tab:e6b}), which confirms that the eraser removes the linearly decodable marker.
\begin{table}[!htbp]\centering\scriptsize\setlength{\tabcolsep}{2.2pt}
\caption{Planted-marker calibration (20 splits per $\rho$): LEACE flag rate, shortcut tax (concordant minus flipped AUC), cosine between recovered and planted direction (in a 64-d PCA space), and AUC on flipped images after erasing the marker and retraining the head.}\label{tab:e6}
\begin{adjustbox}{max width=\linewidth}\begin{tabular}{lcccccccccccc}\toprule & \multicolumn{4}{c}{DINOv2} & \multicolumn{4}{c}{ResNet-50} & \multicolumn{4}{c}{XRV}\\
$\rho$ & flag & tax & cos & retr. & flag & tax & cos & retr. & flag & tax & cos & retr.\\\midrule
0.5 & 0.00 & -0.000 & 0.71 & 0.865 & 0.00 & 0.000 & 0.72 & 0.885 & 0.00 & 0.000 & 0.34 & 0.894\\
0.6 & 0.10 & 0.016 & 0.72 & 0.863 & 0.10 & 0.018 & 0.72 & 0.885 & 0.00 & 0.014 & 0.34 & 0.886\\
0.7 & 0.80 & 0.056 & 0.71 & 0.868 & 0.95 & 0.060 & 0.71 & 0.893 & 0.20 & 0.042 & 0.34 & 0.883\\
0.8 & 1.00 & 0.131 & 0.70 & 0.875 & 1.00 & 0.147 & 0.70 & 0.902 & 0.55 & 0.093 & 0.33 & 0.878\\
0.9 & 1.00 & 0.265 & 0.68 & 0.872 & 1.00 & 0.313 & 0.68 & 0.908 & 0.70 & 0.192 & 0.32 & 0.857\\
1.0 & 0.25 & 0.533 & 0.64 & 0.522 & 0.85 & 0.637 & 0.64 & 0.458 & 0.00 & 0.387 & 0.30 & 0.480\\
\bottomrule\end{tabular}\end{adjustbox}\end{table}

\begin{table}[!htbp]\centering\scriptsize\setlength{\tabcolsep}{2.2pt}
\caption{Planted marker, additional quantities (mean over 20 splits): AUC on concordant and flipped test images, gain in flipped AUC from LEACE on the marker, 95th percentile of the random-direction null gain, and AUC of marker presence from the LEACE residual (0.5 means the marker is no longer linearly decodable).}\label{tab:e6b}
\begin{adjustbox}{max width=\linewidth}\begin{tabular}{lccccc ccccc ccccc}\toprule & \multicolumn{5}{c}{DINOv2} & \multicolumn{5}{c}{ResNet-50} & \multicolumn{5}{c}{XRV}\\
$\rho$ & conc. & flip & gain & p95 & resid. & conc. & flip & gain & p95 & resid. & conc. & flip & gain & p95 & resid.\\\midrule
0.5 & 0.865 & 0.865 & -0.001 & 0.002 & 0.513 & 0.887 & 0.887 & -0.002 & 0.001 & 0.500 & 0.896 & 0.895 & -0.003 & 0.002 & 0.504\\
0.6 & 0.871 & 0.855 & 0.008 & 0.003 & 0.496 & 0.892 & 0.874 & 0.009 & 0.002 & 0.512 & 0.901 & 0.887 & -0.005 & 0.003 & 0.502\\
0.7 & 0.883 & 0.828 & 0.036 & 0.003 & 0.503 & 0.904 & 0.844 & 0.041 & 0.003 & 0.507 & 0.911 & 0.869 & 0.006 & 0.006 & 0.496\\
0.8 & 0.900 & 0.769 & 0.094 & 0.007 & 0.488 & 0.922 & 0.775 & 0.113 & 0.007 & 0.496 & 0.925 & 0.831 & 0.029 & 0.015 & 0.498\\
0.9 & 0.925 & 0.660 & 0.177 & 0.016 & 0.490 & 0.947 & 0.634 & 0.232 & 0.017 & 0.513 & 0.943 & 0.751 & 0.054 & 0.035 & 0.519\\
1.0 & 0.959 & 0.426 & 0.002 & 0.033 & 0.509 & 0.981 & 0.344 & 0.128 & 0.046 & 0.504 & 0.967 & 0.580 & -0.224 & 0.062 & 0.507\\
\bottomrule\end{tabular}\end{adjustbox}\end{table}

\begin{table}[!htbp]\centering\small\setlength{\tabcolsep}{3pt}
\caption{Full audit on the planted marker: number of flagged repetitions out of 50 per $\rho$ for the one-step LEACE criterion (C1) and the full audit, with the number of repetitions counted by the oracle, which ablates the planted direction under the original head (Appendix~\ref{app:additional}).}\label{tab:e6c}
\begin{adjustbox}{max width=\linewidth}\begin{tabular}{l ccc ccc ccc}\toprule & \multicolumn{3}{c}{DINOv2} & \multicolumn{3}{c}{ResNet-50} & \multicolumn{3}{c}{XRV}\\
$\rho$ & C1 & Full & oracle & C1 & Full & oracle & C1 & Full & oracle\\\midrule
0.5 & 0 & 0 & 0 & 0 & 0 & 0 & 0 & 0 & 0\\
0.6 & 5 & 0 & 0 & 5 & 0 & 2 & 1 & 1 & 1\\
0.7 & 40 & 50 & 6 & 46 & 48 & 41 & 14 & 40 & 12\\
0.8 & 50 & 50 & 40 & 50 & 50 & 50 & 31 & 50 & 42\\
0.9 & 50 & 50 & 50 & 50 & 50 & 50 & 40 & 50 & 50\\
1.0 & 12 & 50 & 50 & 40 & 50 & 50 & 0 & 50 & 50\\
\bottomrule\end{tabular}\end{adjustbox}\end{table}

\FloatBarrier
\section{Eraser Transport, Head Inheritance, and CKA}
\label{app:transport}
\paragraph{Transport.} The transport experiments divide the Belarus and RSNA images into three disjoint parts, with 30\% held out for testing and the remainder split 55/45 between fitting the ridge maps and fitting the erasers and probes. The ridge maps are also fit on the Shenzhen and Montgomery images without their labels, and the Belarus/RSNA heads are trained on the full 70\%. The MLP probe has 128 hidden units, and because the erasers and heads are fit on fewer images, own-eraser and native-head AUCs vary from those in Tables~\ref{tab:e1} and~\ref{tab:e2} by up to 0.11 (for example, own-LEACE linear source AUC in ResNet-50 0.554 against 0.446). All comparisons below are made within this split. We fit LEACE in encoder A, map its direction to encoder B through a ridge map, and apply it there, with a random rank-1 eraser as control (Table~\ref{tab:e7}). Transported erasers lower the linear source AUC less than an eraser fit in B itself (DINOv2 to ResNet-50 gives 0.931 against 0.554, and the reverse gives 0.997 against 0.521), the random rank-1 control leaves it at 0.998 to 1.000, and MLP probes decode source at 0.991 or above in every transported condition. The held-out $R^2$ of the ridge maps is 0.14 to 0.36 (Table~\ref{tab:e7b}). The maps are loose and the result tests practical transfer with approximate maps.

\paragraph{Head inheritance.} A Belarus/RSNA-trained head from A applied through the map in B scores AUC 0.467 (ResNet-50 from DINOv2), 0.463 (DINOv2 from ResNet-50), 0.499 (XRV from DINOv2), and 0.541 (DINOv2 from XRV) on source-matched data, within the combined range of the native heads (0.455 to 0.570, Tables~\ref{tab:e1} and~\ref{tab:e7b}), and its scores correlate 0.757 to 0.897 with the native B head. The transported head therefore reproduces much of the scoring behavior of the native confounded head, and source-matched TB classification in B stays within 0.007 AUC under both the own and the transported eraser (Table~\ref{tab:e7b}).

\paragraph{CKA.} Linear CKA \citep{kornblith2019similarity} between XRV and DINOv2 is 0.202 and between ResNet-50 and DINOv2 0.408. Erasing the source direction removes 3.2\% to 4.5\% of the variance and lowers the linear source AUC from 1.000 to between 0.449 and 0.535, while CKA between an encoder and its erased version stays at 0.890 (ResNet-50), 0.930 (DINOv2), and 0.978 (XRV), and cross-encoder CKA falls by 0.055 and 0.045, against 0.00017 for isotropic random rank-1 erasures (Table~\ref{tab:e8}). The random directions were not matched to the 3.2\% to 4.5\% of variance that the source direction carries. In relative terms, the cross-encoder CKA falls by 14\% for ResNet-50 with DINOv2 and by 22\% for XRV with DINOv2. A high similarity score can therefore coexist with a large change in confound decodability, in line with known limits of similarity measures \citep{harvey2024similarity,davari2023reliability}, and representational similarity is best reported together with probes.
\begin{table}[!htbp]\centering\scriptsize\setlength{\tabcolsep}{2.2pt}
\caption{Eraser transport. A LEACE eraser fit in encoder A is mapped to encoder B through a ridge map. Held-out linear source AUC in B (MLP in parentheses).}\label{tab:e7}
\begin{adjustbox}{max width=\linewidth}\begin{tabular}{lccc}\toprule A $\to$ B & B own LEACE & Transported & Random rank-1\\\midrule
DINOv2 $\to$ ResNet-50 & 0.554 (0.986) & 0.931 (0.997) & 1.000 (0.999)\\
ResNet-50 $\to$ DINOv2 & 0.521 (0.991) & 0.997 (0.994) & 1.000 (0.999)\\
DINOv2 $\to$ XRV & 0.552 (0.987) & 0.987 (0.991) & 0.998 (0.999)\\
XRV $\to$ DINOv2 & 0.521 (0.991) & 0.991 (0.993) & 1.000 (0.999)\\
\bottomrule\end{tabular}\end{adjustbox}\end{table}

\begin{table}[!htbp]\centering\scriptsize\setlength{\tabcolsep}{2.2pt}
\caption{Eraser transport and head inheritance on source-matched data (Shenzhen+Montgomery). A ridge map takes encoder A features to encoder B. Held-out $R^2$ of the map in each direction, AUC of a Belarus/RSNA-trained head from A applied through the map in B (stitched), AUC of the native heads, correlation of stitched and native B scores, and matched-data TB detection AUC in B with no eraser, B's own LEACE and the transported LEACE.}\label{tab:e7b}
\begin{adjustbox}{max width=\linewidth}\begin{tabular}{lcccccccccc}\toprule A $\to$ B & $R^2$ A$\to$B & $R^2$ B$\to$A & Stitched head & Native head B & Native head A & Corr. & Det.\ none & Det.\ own & Det.\ transp.\\\midrule
DINOv2 $\to$ ResNet-50 & 0.357 & 0.323 & 0.467 [0.428, 0.509] & 0.464 [0.424, 0.504] & 0.471 [0.433, 0.514] & 0.78 & 0.850 & 0.848 & 0.844\\
ResNet-50 $\to$ DINOv2 & 0.323 & 0.357 & 0.463 [0.426, 0.503] & 0.471 [0.433, 0.514] & 0.464 [0.424, 0.504] & 0.90 & 0.839 & 0.843 & 0.836\\
DINOv2 $\to$ XRV & 0.273 & 0.140 & 0.499 [0.461, 0.540] & 0.570 [0.531, 0.611] & 0.471 [0.433, 0.514] & 0.76 & 0.808 & 0.815 & 0.813\\
XRV $\to$ DINOv2 & 0.140 & 0.273 & 0.541 [0.503, 0.582] & 0.471 [0.433, 0.514] & 0.570 [0.531, 0.611] & 0.84 & 0.839 & 0.843 & 0.846\\
\bottomrule\end{tabular}\end{adjustbox}\end{table}

\begin{table}[!htbp]\centering\scriptsize\setlength{\tabcolsep}{2.2pt}
\caption{Linear centered kernel alignment (CKA) before and after erasing the TB source direction with LEACE (A is the first encoder, B the second). Random rank-1 is the mean over random rank-1 removals.}\label{tab:e8}
\begin{adjustbox}{max width=\linewidth}\begin{tabular}{lcccccccc}\toprule Pair & Source AUC A, A erased & Source AUC B, B erased & CKA(A,B) & CKA(A, A erased) & CKA(B, B erased) & Variance removed A / B & Decrease in CKA(A,B) & Random rank-1 decrease\\\midrule
ResNet-50 / DINOv2 & 1.000, 0.449 & 1.000, 0.512 & 0.408 & 0.890 & 0.930 & 0.045 / 0.043 & 0.055 & 0.00017\\
XRV / DINOv2 & 1.000, 0.535 & 1.000, 0.512 & 0.202 & 0.978 & 0.930 & 0.032 / 0.043 & 0.045 & 0.00017\\
\bottomrule\end{tabular}\end{adjustbox}\end{table}

\FloatBarrier
\section{Additional Analyses}
\label{app:additional}
\paragraph{Baselines on the planted marker.} Table~\ref{tab:x2} compares the full audit with three alternatives applied to the same frozen features: decodability of the marker alone, a performance-gap test in the style of \citet{jimenez2022detecting}, and the ShorT correlation test of \citet{brown2023shortt}, both adapted to frozen features. Decodability alone flagged all 50 repetitions at $\rho=0.5$ for every encoder, where the marker carries no label information, which shows that decodability is insufficient evidence of reliance. The performance-gap test flagged 0 to 1 repetitions at $\rho=0.5$ and 0 to 32 at $\rho=0.9$, which fits its lower power when AUC differs little between marker-present and marker-absent cases. The ShorT test flagged 1 to 10 repetitions at $\rho=0.5$ and 46 to 50 at $\rho=0.9$. The one-step LEACE criterion flagged no repetition at $\rho=0.5$ and 0 to 50 at $\rho=0.9$, with none for RAD-DINO at $\rho=0.9$. As a reference for these counts we use an oracle, which counts a repetition when ablating the planted direction under the original head raises AUC on marker-flipped images by more than 0.02 and by more than the 95th percentile of random directions. The oracle counted 41 repetitions for RAD-DINO at $\rho=0.9$, which shows that the one-step criterion can miss a marker that the head uses. At $\rho=0.7$ the full audit flagged more repetitions than the oracle counted (6 of 50 for DINOv2 and 12 for XRV, Table~\ref{tab:e6c}), which shows that a flag can mark marker information that the original head uses little. The full audit flagged none at $\rho=0.5$ and all 50 at $\rho=0.9$ for each of the five encoders.

\paragraph{Further markers and domains.} Table~\ref{tab:x3} extends the calibration to intensity and texture markers in TB features, a binary cue and a mean shift in the tabular glioma features, and three marker types in malaria features. The full audit flagged no repetition at $\rho=0.5$ in any of the 18 cells and all 50 repetitions at $\rho=0.9$ in 16 of 18. The two exceptions were the intensity marker in RAD-DINO TB features and in DINOv2 malaria features (0 of 50 at $\rho=0.9$ and 0 and 1 of 50 at $\rho=1.0$), where the oracle also counted no repetition. The marker was decodable in both cells and the retrained-head criterion responded to its removal (50 of 50 in Table~\ref{tab:x3}), which indicates that the original heads placed little weight on a marker that a retrained head could exploit. Among the 16 cells flagged in all 50 repetitions at $\rho=0.9$, the oracle counted reliance in all 50 in 7 cells and in at most 25 in 8. In 9 of 18 cells the full audit flagged more repetitions than the oracle at $\rho=0.9$ (50 against 0 for the texture marker in malaria ResNet-50 features). The oracle is a conservative standard for markers that carry large variance, whereas the retrained-head criterion tests whether a head could exploit the marker. The one-step LEACE criterion, which uses the original head, flagged 49 or 50 repetitions in 8 of these 9 cells. A full-audit flag therefore shows that the features carry marker information a retrained head can exploit, and the one-step criterion and the oracle indicate whether the original head uses it.

\paragraph{False flags and natural controls.} Table~\ref{tab:x7} reports 200 repetitions per cell at $\rho=0.5$ for 21 encoder and marker cells. The full audit raised no flag in any cell, and the one-step criterion flagged one repetition in each of three cells. Decodability alone flagged all 200 repetitions in 20 cells and 4 in the RAD-DINO intensity cell. A separate analysis on four disjoint image folds raised a single flag across the 21 combinations (DINOv2 TB texture), and counting each fold as one trial gives upper bounds of 0.53 for the other 20 combinations and 0.75 for this one. Table~\ref{tab:x8} reports the natural controls. In the negative control, source was decodable in all 100 splits for every encoder, and neither the one-step criterion nor the full audit flagged any split. The label-information criterion, which asks whether the source direction alone separates the classes, flagged 25 to 100 of the 100 splits and is therefore reported as a diagnostic outside the verdict of the full audit. In the positive control, a head trained to predict source was flagged by the full audit in all 20 splits for each encoder, whereas the one-step criterion flagged 0 to 20 splits (0 for XRV and RAD-DINO).

\paragraph{Fine-tuned encoders.} Fine-tuned XRV and ResNet-50 classifiers reached AUC 1.000 on held-out Belarus and RSNA images and 0.615 and 0.642 (XRV) and 0.429 and 0.461 (ResNet-50) on the source-matched sets for two fine-tuning seeds (Table~\ref{tab:x1}). After LEACE, a linear probe decoded source at 0.481 to 0.533, whereas an MLP probe still decoded it at 0.998 to 1.000. Linear erasure therefore left the cue available to nonlinear models in the fine-tuned representation. The full audit and the retrained-head criterion flagged all 10 splits in each of the six rows of Table~\ref{tab:x1}, which cover the frozen encoders and both fine-tuning seeds. The one-step criterion varied between seeds (XRV 0 and 10 of 10, ResNet-50 10 and 0 of 10), which indicates that it is less stable across fine-tuning seeds than the retrained-head criterion.

\paragraph{Format isolation.} Harmonization of the TB images by histogram equalization and compression raised the AUC of the Belarus/RSNA-trained detector on Shenzhen for all five encoders (from 0.395 to 0.740 for DINOv2, 0.465 to 0.619 for ResNet-50, 0.501 to 0.802 for XRV, 0.722 to 0.840 for RAD-DINO, and 0.412 to 0.509 for BiomedCLIP), and a stronger harmonization raised it for all five encoders as well (Table~\ref{tab:x4}). The change on Montgomery was smaller and of mixed sign ($-0.084$ to $+0.061$ for the standard variant). Image-level metadata alone predicted TB in Shenzhen at AUC 0.800 and in Montgomery at 0.558. These results are consistent with a format contribution to the failure on Shenzhen and a population difference that harmonization does not remove in Montgomery.

\paragraph{Glioma external cohort.} In the CGGA cohort, the grade-excluded refits reached concordant AUC 0.774 to 0.846 and discordant AUC 0.568 to 0.622 (Table~\ref{tab:x5}). Discordant AUC was lower in CGGA than in TCGA in four of the five variants, and the CGGA values fall in the lower part of the TCGA range (0.563 to 0.812 depending on imputation). A model trained on TCGA reached AUC 0.682 [0.640, 0.724] on concordant and 0.553 [0.458, 0.649] on discordant CGGA cases, and a model trained on CGGA reached 0.872 [0.850, 0.892] and 0.661 [0.565, 0.750] on TCGA, using the two features available in both cohorts (MGMT and 1p/19q codeletion). On all 141 discordant patients the TCGA discordant AUC was 0.738 with TERT status and 0.661 without, and 0.686 and 0.690 after removing the 37 IDH-wildtype lower-grade cases with a TERT promoter mutation, which the WHO 2021 classification assigns to glioblastoma, leaving 104 discordant patients. Discordant AUC is lower than concordant AUC in CGGA and in both transfer directions, which is consistent with a weak grade-independent signal in discordant patients.

\paragraph{Malaria mask validation.} The parasite mask at the reference setting covered 97.3\% of infected cells and 25.8\% of uninfected cells, with mean mask area 0.044 and 0.003 of the cell (Table~\ref{tab:x6}). Mask area separated infected from uninfected cells at AUC 0.957, and the other settings gave 0.910 to 0.959. After masking at the reference setting, the residual area measured with the most permissive setting ($k=1.5$) separated the classes at AUC 0.715. Residual parasite pixels could therefore remain in the parasite-replaced views, which agrees with their AUC of 0.952 to 0.977 in Table~\ref{tab:e5}.

\paragraph{Multiplicity.} Table~\ref{tab:x9} counts the 178 hypothesis tests of the study. Of these, 125 are significant at 0.05 without correction, 110 after Benjamini-Hochberg correction within family, 89 after Holm correction within family, and 56 after Holm correction over all tests. Within family, no TB (48) or malaria (24) ablation-control test remains significant after Holm correction, and 11 and 4 of them remain significant after Benjamini-Hochberg correction. In glioma the residual direction is a zero vector, which makes the residual ablation identical to the shortcut ablation, and the family therefore holds 6 distinct tests, of which 2 (the fixed-head tests on concordant patients and on IDH-mutant glioblastoma) survive Holm correction and 5 survive Benjamini-Hochberg correction. With 200 random directions the smallest attainable $p$-value is 1/201 (0.00498), which exceeds the first Holm threshold in families of 11 or more tests, and with the 30 directions of the retrained-head tests it is 0.032. The counts use the pooled $p$-value of each ablation, and Table~\ref{tab:e3} gives the median over seeds of the per-seed $p$-value. The ablation $p$-values in the main text are uncorrected and describe the variability of the random directions over seeds. We therefore interpret the ablations as effect sizes and base the verdicts on held-out AUCs with bootstrap intervals and on the calibrated flag criteria.

\begin{table}[!htbp]\centering\scriptsize\setlength{\tabcolsep}{3pt}
\caption{Planted corner marker in TB radiographs: flagged repetitions out of 50 for decodability alone (probe), the performance-gap test (Gap), the ShorT correlation test, the one-step LEACE criterion (C1), the full audit (Full), and the oracle count defined in Appendix~\ref{app:additional}.}\label{tab:x2}
\begin{adjustbox}{max width=\linewidth}\begin{tabular}{llcccccc}\toprule
Encoder & $\rho$ & Probe & Gap & ShorT & C1 & Full & Oracle\\\midrule
DINOv2 & 0.5 & 50/50 & 0/50 & 4/50 & 0/50 & 0/50 & 0/50\\
DINOv2 & 0.7 & 50/50 & 15/50 & 40/50 & 40/50 & 50/50 & 6/50\\
DINOv2 & 0.9 & 50/50 & 30/50 & 50/50 & 50/50 & 50/50 & 50/50\\
ResNet-50 & 0.5 & 50/50 & 0/50 & 9/50 & 0/50 & 0/50 & 0/50\\
ResNet-50 & 0.7 & 50/50 & 15/50 & 47/50 & 46/50 & 48/50 & 41/50\\
ResNet-50 & 0.9 & 50/50 & 32/50 & 50/50 & 50/50 & 50/50 & 50/50\\
XRV & 0.5 & 50/50 & 1/50 & 1/50 & 0/50 & 0/50 & 0/50\\
XRV & 0.7 & 50/50 & 10/50 & 29/50 & 14/50 & 40/50 & 12/50\\
XRV & 0.9 & 50/50 & 13/50 & 46/50 & 40/50 & 50/50 & 50/50\\
RAD-DINO & 0.5 & 50/50 & 0/50 & 10/50 & 0/50 & 0/50 & 0/50\\
RAD-DINO & 0.7 & 50/50 & 0/50 & 41/50 & 0/50 & 4/50 & 1/50\\
RAD-DINO & 0.9 & 50/50 & 0/50 & 48/50 & 0/50 & 50/50 & 41/50\\
BiomedCLIP & 0.5 & 50/50 & 1/50 & 4/50 & 0/50 & 0/50 & 0/50\\
BiomedCLIP & 0.7 & 50/50 & 4/50 & 27/50 & 49/50 & 43/50 & 43/50\\
BiomedCLIP & 0.9 & 50/50 & 22/50 & 47/50 & 50/50 & 50/50 & 50/50\\
\bottomrule\end{tabular}\end{adjustbox}\end{table}

\begin{table}[!htbp]\centering\scriptsize\setlength{\tabcolsep}{3pt}
\caption{Calibration of the full audit for further markers and domains: flagged repetitions out of 50 at each marker prevalence $\rho$, the oracle count at $\rho=0.7$ and $0.9$ (repetitions in which ablating the planted direction under the original head recovers AUC), and the retrained-head criterion (C2) at $\rho=0.9$. Glioma markers are a binary cue and a mean shift in the tabular features.}\label{tab:x3}
\begin{adjustbox}{max width=\linewidth}\begin{tabular}{lllccccccc}\toprule
Domain & Encoder & Marker & 0.5 & 0.7 & 0.9 & 1.0 & Oracle 0.7 & Oracle 0.9 & Retrained 0.9\\\midrule
TB & BiomedCLIP & intensity & 0/50 & 46/50 & 50/50 & 50/50 & 32/50 & 50/50 & 50/50\\
TB & BiomedCLIP & texture & 0/50 & 46/50 & 50/50 & 50/50 & 2/50 & 12/50 & 50/50\\
TB & DINOv2 & intensity & 0/50 & 1/50 & 50/50 & 50/50 & 2/50 & 44/50 & 50/50\\
TB & DINOv2 & texture & 0/50 & 49/50 & 50/50 & 50/50 & 8/50 & 22/50 & 50/50\\
TB & RAD-DINO & intensity & 0/50 & 0/50 & 0/50 & 0/50 & 0/50 & 0/50 & 50/50\\
TB & RAD-DINO & texture & 0/50 & 35/50 & 50/50 & 50/50 & 29/50 & 50/50 & 50/50\\
TB & ResNet-50 & intensity & 0/50 & 46/50 & 50/50 & 50/50 & 30/50 & 50/50 & 50/50\\
TB & ResNet-50 & texture & 0/50 & 49/50 & 50/50 & 50/50 & 1/50 & 5/50 & 50/50\\
TB & XRV & intensity & 0/50 & 47/50 & 50/50 & 50/50 & 47/50 & 50/50 & 50/50\\
TB & XRV & texture & 0/50 & 49/50 & 50/50 & 50/50 & 9/50 & 18/50 & 50/50\\
Glioma & tabular & binary & 0/50 & 44/50 & 50/50 & 50/50 & 0/50 & 18/50 & 0/50\\
Glioma & tabular & shift & 0/50 & 40/50 & 50/50 & 50/50 & 0/50 & 3/50 & 42/50\\
Malaria & DINOv2 & corner & 0/50 & 0/50 & 50/50 & 50/50 & 0/50 & 50/50 & 50/50\\
Malaria & DINOv2 & intensity & 0/50 & 0/50 & 0/50 & 1/50 & 0/50 & 0/50 & 50/50\\
Malaria & DINOv2 & texture & 0/50 & 0/50 & 50/50 & 50/50 & 0/50 & 8/50 & 50/50\\
Malaria & ResNet-50 & corner & 0/50 & 11/50 & 50/50 & 50/50 & 0/50 & 50/50 & 50/50\\
Malaria & ResNet-50 & intensity & 0/50 & 27/50 & 50/50 & 50/50 & 12/50 & 50/50 & 50/50\\
Malaria & ResNet-50 & texture & 0/50 & 37/50 & 50/50 & 50/50 & 0/50 & 0/50 & 50/50\\
\bottomrule\end{tabular}\end{adjustbox}\end{table}

\begin{table}[!htbp]\centering\scriptsize\setlength{\tabcolsep}{3pt}
\caption{False flags at no association ($\rho=0.5$) over 200 repetitions per cell: decodability alone (probe), the one-step LEACE criterion (C1) and the full audit, for each marker type.}\label{tab:x7}
\begin{adjustbox}{max width=\linewidth}\begin{tabular}{lccccccccc}\toprule
 & \multicolumn{3}{c}{Corner} & \multicolumn{3}{c}{Intensity} & \multicolumn{3}{c}{Texture}\\ Encoder & Probe & C1 & Full & Probe & C1 & Full & Probe & C1 & Full\\\midrule
DINOv2 & 200/200 & 1/200 & 0/200 & 200/200 & 1/200 & 0/200 & 200/200 & 0/200 & 0/200\\
ResNet-50 & 200/200 & 0/200 & 0/200 & 200/200 & 0/200 & 0/200 & 200/200 & 1/200 & 0/200\\
XRV & 200/200 & 0/200 & 0/200 & 200/200 & 0/200 & 0/200 & 200/200 & 0/200 & 0/200\\
RAD-DINO & 200/200 & 0/200 & 0/200 & 4/200 & 0/200 & 0/200 & 200/200 & 0/200 & 0/200\\
BiomedCLIP & 200/200 & 0/200 & 0/200 & 200/200 & 0/200 & 0/200 & 200/200 & 0/200 & 0/200\\
DINOv2 (malaria) & 200/200 & 0/200 & 0/200 & 200/200 & 0/200 & 0/200 & 200/200 & 0/200 & 0/200\\
ResNet-50 (malaria) & 200/200 & 0/200 & 0/200 & 200/200 & 0/200 & 0/200 & 200/200 & 0/200 & 0/200\\
\bottomrule\end{tabular}\end{adjustbox}\end{table}

\begin{table}[!htbp]\centering\scriptsize\setlength{\tabcolsep}{3pt}
\caption{Natural controls for the TB source cue. In the negative control, acquisition source is decodable but carries no label information (100 splits). In the positive control, a Belarus/RSNA-trained head uses source as the label (20 splits). Flag counts for decodability (probe), the LEACE criterion (C1), the label-information criterion (C3) and the full audit (Full).}\label{tab:x8}
\begin{adjustbox}{max width=\linewidth}\begin{tabular}{lcccccccc}\toprule
 & \multicolumn{4}{c}{Negative control} & \multicolumn{4}{c}{Positive control}\\ Encoder & Probe & C1 & C3 & Full & Probe & C1 & C3 & Full\\\midrule
DINOv2 & 100/100 & 0/100 & 25/100 & 0/100 & 20/20 & 8/20 & 20/20 & 20/20\\
ResNet-50 & 100/100 & 0/100 & 33/100 & 0/100 & 20/20 & 20/20 & 20/20 & 20/20\\
XRV & 100/100 & 0/100 & 82/100 & 0/100 & 20/20 & 0/20 & 20/20 & 20/20\\
RAD-DINO & 100/100 & 0/100 & 95/100 & 0/100 & 20/20 & 0/20 & 20/20 & 20/20\\
BiomedCLIP & 100/100 & 0/100 & 100/100 & 0/100 & 20/20 & 9/20 & 20/20 & 20/20\\
\bottomrule\end{tabular}\end{adjustbox}\end{table}

\begin{table}[!htbp]\centering\scriptsize\setlength{\tabcolsep}{3pt}
\caption{Audit of the TB source cue in fine-tuned encoders. Matched AUC is the AUC of the fine-tuned classifier on the source-matched sets. Source probe AUC after LEACE is shown for a linear and an MLP probe. Flag counts are out of 10 splits (probe: source decodable, C1: LEACE gain, C2: retrained-head drop, C3: label information of the source direction, Full: full audit).}\label{tab:x1}
\begin{adjustbox}{max width=\linewidth}\begin{tabular}{llcccccccc}\toprule
Encoder & Features & Matched AUC & LEACE lin. & LEACE MLP & Probe & C1 & C2 & C3 & Full\\\midrule
XRV & frozen &  &  &  & 10/10 & 0/10 & 10/10 & 10/10 & 10/10\\
XRV & fine-tuned, seed 0 & 0.615 & 0.481 & 0.999 & 10/10 & 0/10 & 10/10 & 8/10 & 10/10\\
XRV & fine-tuned, seed 1 & 0.642 & 0.493 & 1.000 & 10/10 & 10/10 & 10/10 & 1/10 & 10/10\\
ResNet-50 & frozen &  &  &  & 10/10 & 10/10 & 10/10 & 10/10 & 10/10\\
ResNet-50 & fine-tuned, seed 0 & 0.429 & 0.533 & 0.998 & 10/10 & 10/10 & 10/10 & 0/10 & 10/10\\
ResNet-50 & fine-tuned, seed 1 & 0.461 & 0.505 & 0.998 & 10/10 & 0/10 & 10/10 & 0/10 & 10/10\\
\bottomrule\end{tabular}\end{adjustbox}\end{table}

\begin{table}[!htbp]\centering\scriptsize\setlength{\tabcolsep}{3pt}
\caption{Belarus/RSNA-trained detector evaluated on each source-matched set with raw images, with histogram equalization and JPEG compression (standard), and with additional blurring, downsampling, and stronger compression (strong). AUC.}\label{tab:x4}
\begin{adjustbox}{max width=\linewidth}\begin{tabular}{lcccccc}\toprule
 & \multicolumn{3}{c}{$\to$ Shenzhen} & \multicolumn{3}{c}{$\to$ Montgomery}\\ Encoder & Raw & Standard & Strong & Raw & Standard & Strong\\\midrule
DINOv2 & 0.395 & 0.740 & 0.712 & 0.569 & 0.625 & 0.655\\
ResNet-50 & 0.465 & 0.619 & 0.521 & 0.690 & 0.605 & 0.634\\
XRV & 0.501 & 0.802 & 0.784 & 0.673 & 0.705 & 0.683\\
RAD-DINO & 0.722 & 0.840 & 0.852 & 0.762 & 0.823 & 0.792\\
BiomedCLIP & 0.412 & 0.509 & 0.595 & 0.733 & 0.714 & 0.649\\
\bottomrule\end{tabular}\end{adjustbox}\end{table}

\begin{table}[!htbp]\centering\scriptsize\setlength{\tabcolsep}{3pt}
\caption{Grade-excluded refits in the TCGA and CGGA glioma cohorts (IDH status, mean AUC over 20 splits) on concordant and discordant cases. Variants differ in the imputation of missing values and in the features retained. The CGGA refits also use age and sex, which the TCGA file lacks, CGGA has no TERT status, and n/a marks variants without the required input.}\label{tab:x5}
\begin{adjustbox}{max width=\linewidth}\begin{tabular}{lcccc}\toprule
Variant & TCGA conc. & TCGA disc. & CGGA conc. & CGGA disc.\\\midrule
no grade, zero-impute & 0.877 & 0.738 & 0.839 & 0.609\\
no grade, median-impute & 0.806 & 0.812 & 0.846 & 0.619\\
no grade, median plus missing flags & 0.948 & 0.563 & 0.846 & 0.622\\
no grade, no 1p/19q & 0.834 & 0.624 & 0.774 & 0.568\\
no grade, no 1p/19q, no TERT & 0.809 & 0.638 & 0.774 & 0.568\\
age only & n/a & n/a & 0.758 & 0.440\\
1p/19q only & 0.698 & 0.527 & 0.661 & 0.571\\
TERT only & 0.581 & 0.336 & n/a & n/a\\
MGMT only & 0.809 & 0.638 & 0.535 & 0.506\\
\bottomrule\end{tabular}\end{adjustbox}\end{table}

\begin{table}[!htbp]\centering\scriptsize\setlength{\tabcolsep}{3pt}
\caption{Validation of the parasite mask on 600 infected and 600 uninfected cells. Area is the mean mask fraction of the cell, coverage the fraction of cells with any mask, AUC the separation of infected from uninfected cells by mask area, and IoU the overlap with the reference setting (adaptive, $k=2.5$).}\label{tab:x6}
\begin{adjustbox}{max width=\linewidth}\begin{tabular}{lcccccc}\toprule
Setting & Area inf. & Area uninf. & Cov. inf. & Cov. uninf. & AUC & IoU\\\midrule
adaptive, $k=1.5$ & 0.068 & 0.012 & 0.988 & 0.620 & 0.910 & 0.566\\
adaptive, $k=2.0$ & 0.054 & 0.006 & 0.977 & 0.407 & 0.941 & 0.770\\
adaptive, $k=2.5$ & 0.044 & 0.003 & 0.973 & 0.258 & 0.957 & 1.000\\
adaptive, $k=3.0$ & 0.038 & 0.002 & 0.967 & 0.203 & 0.959 & 0.865\\
adaptive, $k=3.5$ & 0.033 & 0.002 & 0.955 & 0.162 & 0.955 & 0.793\\
adaptive, $k=2.5$, no opening & 0.046 & 0.004 & 0.983 & 0.458 & 0.954 & 0.833\\
HSV rule & 0.021 & 0.003 & 0.950 & 0.068 & 0.952 & 0.515\\
\bottomrule\end{tabular}\end{adjustbox}\end{table}

\begin{table}[!htbp]\centering\scriptsize\setlength{\tabcolsep}{3pt}
\caption{Hypothesis tests by family and the number significant at 0.05 before correction, after Holm and Benjamini-Hochberg correction within each family, and after Holm correction over all tests. Permutation $p$-values are bounded below by 1/1001, the malaria view and glioma refit tests use a normal approximation, and ablation tests use the pooled $p$-value over seeds. The negative-control flags of Table~\ref{tab:x8} are counts without a $p$-value and are reported there. The glioma ablation family counts the six distinct shortcut tests, because the residual direction is a zero vector.}\label{tab:x9}
\begin{adjustbox}{max width=\linewidth}\begin{tabular}{lccccc}\toprule
Family & Tests & Raw & Holm (family) & BH (family) & Holm (all)\\\midrule
Malaria ablation controls & 24 & 11 & 0 & 4 & 0\\
TB format isolation & 30 & 28 & 28 & 28 & 0\\
Glioma refits (TCGA and CGGA) & 16 & 8 & 5 & 8 & 2\\
TB ablation controls & 48 & 19 & 0 & 11 & 0\\
Glioma ablation controls & 6 & 5 & 2 & 5 & 0\\
Malaria view tests & 54 & 54 & 54 & 54 & 54\\
All tests & 178 & 125 & 89 & 110 & 56\\
\bottomrule\end{tabular}\end{adjustbox}\end{table}

\FloatBarrier
\section{Analysis Plan}
\label{app:flags}
Decision thresholds such as the 0.02 flag margin follow an internal analysis plan and are common to all encoders, markers, and domains. Because the decision rules choose each follow-up test from earlier verdicts, the evidence is reported at two levels. The false-flag bound of 0.015 applies to the automated full audit on planted markers, and the verdicts in the natural settings rest on held-out AUCs with bootstrap intervals, with corrections over all hypothesis tests in Table~\ref{tab:x9}.

\FloatBarrier
\section{Limitations}
\label{app:limits}
(1)~TB positives and RSNA normals differ in both format and source population, and the source-matched Shenzhen and Montgomery data differ in population again, which limits what harmonization can show about format (Table~\ref{tab:x4}). Metadata alone predict TB within the source-matched data (AUC 0.748). (2)~The planted markers are synthetic (corner, intensity, and texture patterns in images, a binary cue, and a mean shift in tabular features), and the error rates apply to cues of these forms. (3)~Sensitivity varies by encoder, and on the corner marker at $\rho=0.7$ the full audit flagged 4 of 50 repetitions for RAD-DINO and 40 for XRV against 43 to 50 for the other three encoders (Table~\ref{tab:x2}). In addition, the flag rate of the one-step criterion falls between $\rho=0.9$ and $\rho=1.0$ for all three main encoders (to 0.00 for XRV, 0.25 for DINOv2 and 0.85 for ResNet-50). (4)~The glioma data are tabular, the TCGA file has no age or sex, and the TCGA discordant set has 141 patients. (5)~Malaria masks were checked against infected and uninfected cell labels on 1{,}200 cells (Table~\ref{tab:x6}) and masked cells retain residual signal (AUC 0.715), patient groups are parsed from file names (200 groups), and 25.0\% of groups are single-class. (6)~Intervals reflect resampling of test images or patients and exclude training variance, and the ablation controls use 10 seeds (TB and malaria) or 30 seeds (glioma). (7)~Grayscale conversion and the cell silhouette view test complementary aspects of the image, and residual staining and background cues may persist in both. (8)~Fine-tuned encoders were studied for two encoders and two seeds (Table~\ref{tab:x1}). (9)~Ablation and erasure act on frozen representations, which limits the audit to dependence of the classifier on a variable and leaves causes in the clinical data-generating process to other designs. (10)~The planted-marker calibration evaluates the one-step criterion and the full audit, and the full audit flags marker information that the original head may not use (Table~\ref{tab:x3}). (11)~The TB extrapulmonary verdict rests on XRV, DINOv2, and ResNet-50 (Table~\ref{tab:e3}), in which ablating the direction changed positive-class accuracy by at most 0.003. (12)~The 20 splits per marker prevalence (upper bound of 0.14 on the false-flag rate, Section~\ref{sec:res-cal}) and the 200 repetitions at $\rho=0.5$ (upper bound of 0.015) resample the same images, and both bounds describe these image sets.

\section{Reproducibility}
\label{app:repro}
Code, result files, and the scripts that generate the result tables and data figures \iffinal are available at \url{https://github.com/rezsam09/Confound-Auditing-in-Medical-Classifiers}\fi.\par\vspace*{-\baselineskip}

\end{document}